\documentclass[Afour,sageh,times]{sagej}
\ifdefined\pdfminorversion
\fi

\usepackage{placeins}
\usepackage{makecell,multirow,pifont,tabularx}
\usepackage[table]{xcolor}
\usepackage{nicematrix}
\usepackage{tikz}
\newcommand{\MethodColumnShade}[2]{%
  \begin{tikzpicture}
    \clip (1-|1) rectangle (last-|last);
    \fill[blue!5]
      ([xshift=-\tabcolsep]#1-#2-medium.north west)
      rectangle
      ([xshift=\tabcolsep]\arabic{iRow}-#2-medium.south east);
  \end{tikzpicture}%
}

\usepackage[caption=false]{subfig}
\usepackage[inline]{enumitem}
\setlist[itemize,enumerate]{topsep=3pt,itemsep=2pt,parsep=0pt,partopsep=0pt}
\newcommand{\cmark}{{\color{green!70!black}\ding{51}}}
\newcommand{\xmark}{{\color{red}\ding{55}}}
\usepackage[ruled,vlined]{algorithm2e}
\usepackage[colorlinks=true,allcolors=black,citecolor=blue,bookmarksnumbered]{hyperref}
\graphicspath{{figures/}}

\makeatletter
\def\@maketitle{\null\vspace*{-20pt}
  {\sffamily\raggedright\titlesize\bfseries\@title\par}
  \vskip 14pt
  {\sffamily\raggedright\large\bfseries\@author\par}
  \vskip 22pt
  \noindent\usebox\absbox\par
  \vskip 12pt
  {\noindent\sffamily\normalsize\@keywords\par}\vskip 18pt}
\def\ps@preprint{\let\@oddfoot\@empty\let\@evenfoot\@empty
  \def\@oddhead{\small\itshape VIStream\hfill Author preprint\quad\thepage}
  \let\@evenhead\@oddhead}
\let\ps@title\ps@preprint
\makeatother

\begin{document}

\runninghead{VIStream}
\title{VIStream: Visual-Inertial Fusion with Streaming 3D Model for Robust Tracking and Dense Reconstruction}
\author{Yuantai Zhang\affilnum{1}, Artem Voronov\affilnum{1}, Hongjia Zhai\affilnum{1} and Xingxing Zuo\affilnum{1}}
\affiliation{\affilnum{1}Mohamed bin Zayed University of Artificial Intelligence, Abu Dhabi, United Arab Emirates}
\corrauth{Xingxing Zuo, Division of Computing and Mathematical Sciences, Mohamed bin Zayed University of Artificial Intelligence, Masdar City, Abu Dhabi, United Arab Emirates.}
\email{xingxing.zuo@mbzuai.ac.ae}

\begin{abstract}
Streaming 3D models enable online dense reconstruction, but accumulated pose drift and inconsistent scale limit their reliability in robotics. Visual-inertial estimators provide metric motion information yet remain vulnerable to degraded visual observations. We present VIStream, a tightly coupled system that combines a streaming 3D model with a visual-inertial estimator for robust pose estimation and real-time metric-scale dense reconstruction. VIStream incorporates a feature-free visual-inertial initialization method that robustly and reliably estimates the minimal set of initial states from predicted geometry and inertial measurements within short observation windows. During streaming estimation, we introduce model-derived factors that tightly fuse model predictions with sensory measurements within a unified graph optimization framework. To accommodate drift and scale variation in model predictions, we propose model adaptation parameters comprising shared geometric alignment and per-frame depth-scale. A hybrid keyframe architecture and asynchronous CPU--GPU execution enable real-time estimation alongside streaming model inference. Extensive experiments across indoor and outdoor environments, varied motion regimes, and visually degraded conditions demonstrate accurate odometry, robust tracking, and finely detailed metric reconstruction. Compared with baselines, VIStream reduces ATE by 13\% on Oxford Spires and mean relative translation error by 32\% on KITTI-360. 
It also significantly improves dense reconstruction quality on the Oxford Spires dataset, increasing the F1 score at a 10\,cm from 0.16 to 0.45.
On UMA-VI, VIStream achieves the highest success rate under visually degraded conditions. More visualization results and source code will be made available on our project page: \url{https://rcl-robotics.github.io/VIStream/}.

\end{abstract}
\keywords{Visual-inertial navigation systems (VINS), feed-forward models, 3D reconstruction, visual-inertial initialization}
\maketitle

\section{Introduction}

Real-time pose estimation and reconstruction of the surrounding environment are fundamental capabilities in robotics. They are prerequisites for robot applications requiring low latency such as autonomous driving~\citep{Yu2026ReconDrive}, exploration~\citep{Placed2023SurveyActive}, inspection~\citep{Bircher2018RecedingHorizon}, and manipulation~\citep{Breyer2021VolumetricGrasping,Zeng2026StableHand}. For real-time mapping, the map must be incrementally updated as new observations arrive, with sufficient detail and accuracy to support planning and interaction. This requires consistent estimates of motion and geometry over long sequences, where small errors in a short horizon can be accumulated and deteriorate the entire reconstruction. Efficient online maintenance of the map with streaming sensory observations also requires smart management of computational cost and memory use, especially when the mapped environment grows.

Feed-forward 3D visual foundation models have advanced scene reconstruction by learning geometric relationships from images~\citep{Stary2025UnderstandingMultiView}. They predict dense pointmaps in a common coordinate frame~\citep{Wang2024DUSt3RGeometric,Yang2025Fast3R3D}, or jointly estimate camera parameters and scene geometry from multiple views~\citep{Wang2025VGGTVisuala,Wang2026Pi3,keetha2026mapanything}. However, the memory and computation required for joint multi-view inference grow with the streamed images. Chunk-based systems such as VGGT-SLAM~\citep{Maggio2025VGGTSLAM,Maggio2026VGGTSLAM2} address this limitation by treating long-sequence reconstruction as the registration of locally predicted submaps through overlapping observations~\citep{Xu2026F2SLAM}. This limits the number of images processed jointly, but geometric predictions from different chunks can disagree in overlapping regions, degrading submap alignment and allowing drift to accumulate~\citep{Xiong2026VGGTMotion,Elflein2026VGGT3}. Batching several images for inference also delays reconstruction updates, even when overall throughput supports real-time operation. To keep memory use bounded during sequential inference, streaming models compress past observations into a fixed-size recurrent state~\citep{Wang2025Continuous3D}, or combine recurrent memory with attention over a fixed-size local window~\citep{Cheng2026HorizonStream}. These models predict camera poses and scene geometry incrementally as new images arrive. However, models trained to predict metric geometry essentially rely on learned visual priors for scale, and models can also accumulate trajectory drift and exhibit degraded reconstruction accuracy~\citep{Chen2026LingBotMap,Liu2026SUREMap}.

Streaming 3D models follow an online estimation paradigm similar to that of simultaneous localization and mapping (SLAM), updating pose estimates and scene geometry as new observations arrive. Visual-inertial navigation systems (VINS) enable accurate and robust metric state estimation by fusing complementary visual and inertial measurements~\citep{Leutenegger2014KeyframeBasedVisualInertial,Qin2018VINSMonoRobust, Geneva2020OpenVINSResearch}. Integrating inertial measurements can provide reasonable short-term egomotion estimation with metric scales, while visual observations can compensate for inertial estimation drift by providing exteroceptive constraints. In typical VINS systems, metric poses, linear velocity, and inertial sensor biases are usually jointly estimated in filter-based or factor graph optimization-based frameworks. However, visually degraded conditions, such as low texture, motion blur, and illumination changes, can reduce estimation accuracy and system robustness~\citep{Ebadi2024PresentFuture}.

Learned geometric priors from streaming models provide rich information about egomotion and scene structure, particularly in challenging scenarios where conventional visual estimation methods struggle. In turn, visual-inertial estimation provides metric-scale motion estimates that can enhance scale consistency in long-sequence dense reconstruction.
The key question is: \textit{How should we reformulate VINS with feed-forward 3D models for robust pose estimation and metric online reconstruction?}

To address this, we present \textbf{VIStream}, a tightly coupled real-time VINS for robust state estimation and online metric-scale 3D dense reconstruction, enabled by streaming 3D visual foundation models. VIStream fuses geometry and poses predicted by a streaming 3D model with visual and inertial measurements in a factor graph, allowing the predicted geometry to support robust pose estimation while metric pose estimates guide the dense reconstruction. For initialization of VIStream, we adopt the feature-free visual-inertial method introduced in our prior conference work~\citep{Zhang2026FeatureFreeInitialization}. Together, these components extend our earlier initialization work into a complete streaming visual-inertial dense reconstruction system.
The main contributions of this work can be summarized as follows:
\begin{itemize}
    \item We introduce \textbf{VIStream}, a tightly coupled factor graph-based visual-inertial system that integrates streaming 3D models for robust pose estimation and online metric-scale dense reconstruction, combining learned geometric priors from streaming 3D models with visual and inertial measurements.
    \item We integrate our feature-free visual-inertial initialization method~\citep{Zhang2026FeatureFreeInitialization} into VIStream, enabling reliable initialization from short observation windows and improving robustness under degraded visual conditions.
    \item 
    We introduce model adaptation parameters, including a shared alignment transformation and per-frame depth scales, to account for reference-frame drift and depth-scale variations in streaming predictions. The shared alignment transformation compensates for accumulated reference-frame drift, while the per-frame depth scales leverage tracked landmarks as metric anchors to enhance consistency across depth predictions.
    
    \item We formulate multiple model-derived factors to tightly fuse predicted scene geometry and egomotion with visual and inertial measurements. A hybrid keyframe architecture with asynchronous CPU--GPU execution supports visual-inertial estimation and model inference at different rates for real-time operation.
    \item Extensive experiments on public and self-collected datasets validate feature-free initialization, pose estimation, and metric-scale dense reconstruction. Our initializer achieves a 94.7\% success rate on TUM-VI, outperforming the second-best method by 14.5\%. VIStream achieves the lowest mean position ATE of 0.75\,m on Oxford Spires and the lowest mean relative translation error of 1.23\% on KITTI-360. In visually degraded scenarios on UMA-VI, VIStream ties for the highest tracking success rate. For reconstruction, VIStream achieves the highest mean F1 score at all three distance thresholds on Oxford Spires.
\end{itemize}

\section{Related Work}
\subsection{Visual-Inertial Initialization}
\label{sec:rw_initialization}
Monocular visual-inertial initialization establishes metric scale, gravity direction, velocity, and inertial biases for subsequent estimation. Dynamic initialization recovers these quantities during motion without requiring a stationary start. One common strategy first reconstructs an up-to-scale visual trajectory, then aligns it with inertial measurements~\citep{Kneip2011DeterministicInitialization,Qin2017RobustInitialization}, as in VINS-Mono~\citep{Qin2018VINSMonoRobust} and visual-inertial ORB-SLAM~\citep{Mur-Artal2017VisualInertialMonocular}. Subsequent work accounts for IMU uncertainty through maximum-a-posteriori estimation~\citep{Campos2020InertialOnlyOptimization} or derives analytical solutions for inertial parameter recovery~\citep{Zuniga-Noel2021AnalyticalSolution,Wei2022AnalyticalTwoStage}. An alternative jointly solves for motion and scene structure from feature observations and inertial measurements~\citep{Dong-Si2012Estimatorinitialization,Martinelli2014ClosedFormSolution,DominguezConti2018Initialization}. Extensions incorporate gyroscope bias estimation~\citep{Kaiser2017SimultaneousState} and use observability and consensus tests to reject unreliable solutions~\citep{Campos2019FastRobust}. Reduced formulations analytically eliminate depth and point variables from joint visual-inertial constraints to obtain a smaller linear system~\citep{Evangelidis2021Revisiting}. More recently, DRT~\citep{He2023RotationTranslationDecoupledSolution} and sqrtVINS~\citep{Peng2025sqrtmathbfVINS} reduce the initial solve by avoiding explicit 3D point reconstruction. Learned monocular depth priors further constrain scene geometry during visual-inertial initialization, through visual-inertial bundle adjustment or a linear initialization system~\citep{Zhou2022LearnedMonocular,Merrill2024Fastrobust}. MAC-I$^2$~\citep{Fei2026MACI2} uses learned covariance estimates to weight visual and inertial residuals in joint initialization and calibration. However, all aforementioned methods implicitly or explicitly rely on visual correspondences. Establishing and validating these associations adds processing overhead and makes initialization sensitive to tracking or matching errors. Feature-free initialization~\citep{Zhang2026FeatureFreeInitialization} avoids a separate correspondence-estimation stage by parameterizing 3D scenes predicted by a feed-forward model with scale variables. Using predicted geometry expressed in a common reference frame, it constructs source-pixel reprojection constraints without explicit feature tracking or independent landmark estimation.

\subsection{Visual-Inertial State Estimation}
\label{sec:rw_fusion}
Classical visual-inertial odometry combines image observations and inertial measurements through filtering or nonlinear optimization~\citep{Huang2019VisualInertialNavigation,Geneva2025EfficientConsistent}. OpenVINS~\citep{Geneva2020OpenVINSResearch} uses the Multi-State Constraint Kalman Filter (MSCKF)~\citep{Mourikis2007MSCKF} to fuse feature tracks and inertial measurements. Further filtering developments improve consistency by exploiting estimation symmetries~\citep{vanGoor2023EqVIO}. sqrtVINS~\citep{Peng2025sqrtmathbfVINS} uses square-root covariance updates to improve numerical stability and computational efficiency. QVIO2~\citep{Peng2025QVIO2Quantized} reduces communication requirements by quantizing either visual measurements or residuals and derives a unified maximum a posteriori estimator. Optimization-based systems combine visual reprojection or photometric residuals with inertial constraints in a joint optimization~\citep{Leutenegger2014KeyframeBasedVisualInertial,Qin2018VINSMonoRobust,Stumberg2022DMVIODelayed}, with map reuse and loop closure supporting longer trajectories~\citep{Campos2021ORBSLAM3}. PIPO-SLAM~\citep{Ge2024PIPOSLAMLightweight} pursues lightweight estimation through pose-only geometry and preintegration merging.  These formulations have also been extended to incorporate structural regularity~\citep{Zou2019StructVIOVisualInertial} and robot kinematics~\citep{Wisth2023VILENSVisual}, and to estimate human motion~\citep{Henning2023BodySLAMFast}.

With visual input alone, DROID-SLAM~\citep{Teed2021DROIDSLAM} and DPVO~\citep{Teed2023DeepPatchVO} use learned frontends to refine dense and patch-based correspondences, respectively, coupling these updates with differentiable bundle adjustment for pose and depth estimation. MAC-VO~\citep{Qiu2025MACVO} propagates learned matching and depth uncertainty into metric 3D covariance and uses it to weight keypoint-registration residuals. Following this paradigm, VIO methods use learning to enhance visual representations and correspondences~\citep{Almalioglu2022SelfVIO,Ning2026DoesRobust} or improve inertial motion and sensor-error models. Adaptive VIO~\citep{Pan2024AdaptiveVIO} and iSLAM~\citep{Fu2024ISLAM} use backend optimization feedback to train or adapt their learned visual and inertial frontends. Super Odometry~\citep{Zhao2025ResilientOdometry,Zhao2025TartanIMU} adopts an online training paradigm for its learned inertial model to support odometry when external observations degrade. Learned geometric priors and dense scene representations also provide constraints for motion estimation. CodeVIO~\citep{Zuo2021CodeVIOVisualInertialOdometry} and AB-VINS~\citep{Merrill2024VisualInertialSLAM} introduce compact depth codes or low-dimensional depth corrections, allowing predicted geometry and navigation states to be jointly refined without optimizing an independent depth variable for every pixel. Dense SLAM methods also use neural implicit fields or Gaussian maps to reconstruct scenes and refine poses~\citep{Zhu2022NICESLAM,Wu2025VINGSMono,Lang2026GaussianLIC2}.

\begin{figure*}[t]
    \centering
    \includegraphics[width=\textwidth]{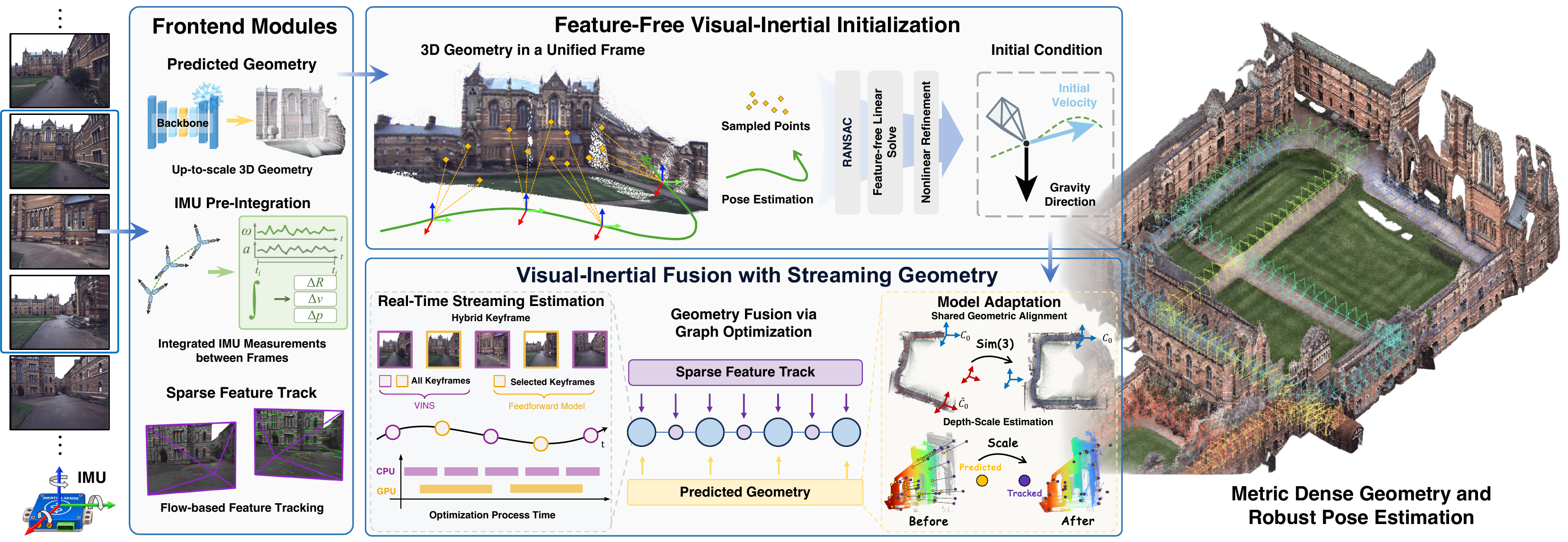}
    \caption{Overview of VIStream. The frontend predicts up-to-scale 3D geometry, tracks sparse visual features, and preintegrates IMU measurements. Feature-free visual-inertial initialization uses the predicted geometry and inertial measurements in a linear solve followed by nonlinear refinement to estimate metric scale, initial velocity, and gravity direction. During streaming estimation, a hybrid keyframe architecture selects keyframes for model inference, while graph optimization fuses model predictions with feature tracks and inertial measurements. Shared geometric alignment and per-frame depth-scale estimation adapt the model predictions to the visual-inertial estimates. VIStream delivers robust pose estimates and a dense 3D map at metric scale.}
    \label{fig:system_overview}
\end{figure*}

\subsection{3D Reconstruction with Feed-Forward Models}
\label{sec:rw_reconstruction}
Classical image-based 3D reconstruction typically begins with structure-from-motion (SfM), which estimates camera parameters and sparse scene structure from feature correspondences through triangulation and bundle adjustment~\citep{Schonberger2016StructurefromMotionRevisited}. Multi-view stereo (MVS) then uses the estimated camera parameters to recover dense depth maps and fuse them into a dense 3D reconstruction~\citep{Schonberger2016PixelwiseViewSelection}. Emerging feed-forward models simplify this pipeline by learning to predict dense geometry directly from images. DUSt3R~\citep{Wang2024DUSt3RGeometric} regresses dense pointmaps for an image pair in a common coordinate frame without requiring known camera parameters. Subsequent models extend geometric prediction beyond image pairs. VGGT~\citep{Wang2025VGGTVisuala} jointly predicts camera parameters, depth maps, and pointmaps from any number of images. Related architectures explore larger image collections and permutation-equivariant prediction~\citep{Yang2025Fast3R3D,Wang2026Pi3}, while recent work improves computational and memory efficiency~\citep{Wang2026VGGTOmega,Elflein2026VGGT3}. For long videos, however, processing all frames jointly can exceed the available GPU memory, making full-sequence inference impractical.

Streaming models process incoming images incrementally by carrying geometric context across successive predictions~\citep{wang20243d,streamVGGT}. CUT3R~\citep{Wang2025Continuous3D} uses a persistent recurrent state to predict metric pointmaps and camera poses. TTT3R~\citep{Chen2026TTT3R3D} reformulates CUT3R's recurrent state updates as test-time training (TTT), using an adaptive update rate to reduce forgetting. LingBot-Map~\citep{Chen2026LingBotMap} organizes context around anchor frames, a local window, and compressed trajectory memory. To maintain consistency beyond a model's local context, SLAMFormer-$\infty$~\citep{Fang2026SLAMFormerInfinity} uses reference images and poses as memory conditions that define local coordinates and scale. Its backend repeatedly applies the same transformer over a pose-geometry graph to refine camera poses and pointmaps. HorizonStream~\citep{Cheng2026HorizonStream} combines local geometric attention with recurrent long-term memory. These mechanisms extend the useful reconstruction horizon, but compressed history can lose geometric detail, and limited effective memory leaves model predictions susceptible to drift over long sequences. Although some models predict metric scale, their estimates still rely on learned visual priors. Loop closure can reduce accumulated drift, but requires suitable revisits.

Tracking provides additional constraints for predicted geometry. MASt3R-SLAM~\citep{Murai2025MASt3RSLAMRealTime} integrates predicted pairwise pointmaps into visual tracking and geometric fusion. Building on these visual constraints, MASt3R-Fusion~\citep{zhou2025mast3r} incorporates IMU and GNSS measurements for metric motion estimation. ScaRF-SLAM~\citep{zhang2026scarfslam} decouples classical SLAM tracking from feed-forward 3D prediction, using the SLAM trajectory to align predicted scenes. Chunk-based systems reconstruct short image windows and register the resulting local geometry in a common coordinate frame~\citep{Deng2025VGGTLong,Liu2025SLAM3R}. VGGT-SLAM~\citep{Maggio2025VGGTSLAM,Maggio2026VGGTSLAM2} addresses projective ambiguity through $\mathrm{SL}(4)$ transformations and uses graph optimization with loop closure to align local reconstructions. However, producing reconstructions chunk by chunk requires buffering multiple images before joint inference, introducing latency that limits frame-by-frame responsiveness.

\section{Problem Formulation and System Overview}
\label{sec:problem_formulation}
VIStream delivers a metric trajectory and dense reconstruction from calibrated monocular images, IMU measurements, and feed-forward 3D predictions. Images provide visual observations and input to the geometry model, while inertial measurements constrain metric motion and scale.

\subsection{Notation and Measurement Models}
\label{sec:notation}
Let $G$ denote the gravity-aligned global frame, and let $I_i$ and $C_i$ denote the IMU and camera frames at timestamp $t_i$. The first image timestamp $t_0$ defines the reference frames $I_0$ and $C_0$. We write $ {}^{A}_{B}\mathbf{R}\in\mathrm{SO}(3)$ for the rotation from frame $B$ to frame $A$, and $ {}^{A}\mathbf{p}_{B}\in\mathbb{R}^{3}$ for the position of the origin of $B$ expressed in $A$. The rigid transformation $ {}^{A}_{B}\mathbf{T}\in\mathrm{SE}(3)$ comprises the rotation $ {}^{A}_{B}\mathbf{R}$ and translation $ {}^{A}\mathbf{p}_{B}$.

We assume synchronized camera and IMU measurements with known extrinsics $\{{}^{C}_{I}\mathbf{R},{}^{C}\mathbf{p}_{I}\}$. At initialization, we choose the origin and yaw of $G$ so that the first IMU pose estimate has zero position and yaw. The initial rotation $ {}^{G}_{I_0}\mathbf{R}$ is recovered from the estimated gravity direction under this yaw convention.

Let $\mathbf p_{f_m}$, $m=1,\ldots,M$, denote the positions of tracked visual features in $G$. An observation of $\mathbf p_{f_m}$ in image $\mathcal I_i$ is represented by normalized coordinates $\mathbf z_{i,m}=[u_{i,m},v_{i,m}]^{\mathsf T}$ after calibration and distortion correction. Its image coordinates follow the projection model
\begin{align}
    \mathbf{z}_{i,m}
      &= \pi\!\left({}^{C_i}\mathbf{p}_{f_m}\right)
         + \mathbf{n}^{C}_{i,m}, \notag\\
    {}^{C_i}\mathbf{p}_{f_m}
      &= {}^{C}_{I}\mathbf{R}\,{}^{I_i}_{G}\mathbf{R}
         \left({}^{G}\mathbf{p}_{f_m}-{}^{G}\mathbf{p}_{I_i}\right)
         + {}^{C}\mathbf{p}_{I},
    \label{eq:camera_measurement}
\end{align}
where $\pi([x,y,z]^{\mathsf T})=[x/z,y/z]^{\mathsf T}$ for $z>0$, and  the $\mathbf{n}$ terms denote measurement noise.

We model the gyroscope and accelerometer outputs as
\begin{align}
    \widetilde{\boldsymbol{\omega}}_i
      &= \boldsymbol{\omega}_i+\mathbf{b}_{\omega_i}
         +\mathbf{n}_{\omega_i}, \notag\\
    \widetilde{\mathbf{a}}_i
      &= \mathbf{a}_i+{}^{I_i}_{G}\mathbf{R}\,{}^{G}\mathbf{g}
         +\mathbf{b}_{a_i}+\mathbf{n}_{a_i},
    \label{eq:imu_measurement}
\end{align}
where $\mathbf{a}_i$ is the translational acceleration expressed in $I_i$, $\mathbf{b}_{\omega_i}$ and $\mathbf{b}_{a_i}$ are sensor biases. We define $ {}^{G}\mathbf{g}=[0,0,g]^{\mathsf T}$ as the gravity vector in $G$, where $g=9.81\,\mathrm{m/s^2}$ is the magnitude of gravitational acceleration.

The inertial kinematic model~\citep{Savage1998StrapdownInertiala} gives the discrete-time propagation from timestamp $t_i$ to $t_j$ as
\begingroup

\begin{align}
    {}^{G}_{I_j}\mathbf{R}
      &= {}^{G}_{I_i}\mathbf{R}\,{}^{I_i}_{I_j}\Delta\mathbf{R} , \notag\\
    {}^{G}\mathbf{v}_{I_j}
      &= {}^{G}\mathbf{v}_{I_i}
         -{}^{G}\mathbf{g}\Delta t_{i,j}
         +{}^{G}_{I_i}\mathbf{R}\,{}^{I_i}\Delta\mathbf{v}_{I_j}, \notag\\
    {}^{G}\mathbf{p}_{I_j}
      &= {}^{G}\mathbf{p}_{I_i}
         +{}^{G}\mathbf{v}_{I_i}\Delta t_{i,j}
         -\tfrac12{}^{G}\mathbf{g}\Delta t_{i,j}^{2}
         +{}^{G}_{I_i}\mathbf{R}\,{}^{I_i}\Delta\mathbf{p}_{I_j}.
    \label{eq:imu_propagation}
\end{align}
\endgroup
where $\Delta t_{i,j}=t_j-t_i$. The terms $\{{}^{I_i}_{I_j}\Delta\mathbf{R},{}^{I_i}\Delta\mathbf{v}_{I_j},{}^{I_i}\Delta\mathbf{p}_{I_j}\}$ are the IMU preintegration measurements, representing the preintegrated rotation, velocity, and position over this interval~\citep{Lupton2012VisualInertialAidedNavigation,Forster2015IMUPreintegration}. Their covariance is computed by propagating the IMU measurement noise~\citep{Forster2015IMUPreintegration}.

The visual-inertial state at $t_i$ is
\begin{equation}
    \mathbf{x}_i=
    \left\{
    {}^{G}_{I_i}\mathbf{R},{}^{G}\mathbf{p}_{I_i},
    {}^{G}\mathbf{v}_{I_i},\mathbf{b}_{\omega_i},\mathbf{b}_{a_i}
    \right\}.
    \label{eq:vi_state}
\end{equation}
Its orientation has three local degrees of freedom, giving a 15-dimensional local state.

\subsection{Feed-Forward 3D Models}
\label{sec:feedforward_models}
The feed-forward model takes an image set and predicts per-image point clouds expressed in the reference camera frame $C_0$. For image $\mathcal{I}_i$, we write the prediction as
\begingroup

\begin{equation}
    \bar{\mathcal{P}}_i^{C_0}
    =
    \left\{
      \left({}^{C_0}\bar{\mathbf{p}}_{o_{i,k}},c_{i,k}\right)
      \,\middle|\, k\in\Omega_i
    \right\},
    \label{eq:model_prediction}
\end{equation}
\endgroup
where $\Omega_i$ is the set of pixel indices in image $\mathcal{I}_i$, $ {}^{C_0}\bar{\mathbf{p}}_{o_{i,k}}$ is the predicted 3D point associated with pixel $k$, and $c_{i,k}\in\mathbb{R}^{1}$ is its predicted simplified confidence score. The point index $k$ is local to each image and does not imply cross-image correspondence. A bar denotes an up-to-scale quantity. Let $\bar D_i$ denote the predicted camera-frame depth map in model units. Its value $\bar D_i(k)$ is the predicted depth of camera frame $C_i$ at pixel $k$.

\subsection{System Overview}
\label{sec:system_overview}

Figure~\ref{fig:system_overview} presents an overview of VIStream. The frontend performs feed-forward 3D prediction, IMU preintegration, and sparse visual feature tracking. For visual-inertial initialization, predicted geometry and IMU measurements are used in a feature-free linear solve to estimate metric scale, initial velocity, and gravity, followed by feature-free nonlinear refinement, as detailed in Sec.~\ref{sec:initialization}.

During streaming estimation, factor graph optimization fuses predicted geometry and egomotion with tracked visual features and IMU measurements. Shared geometric alignment and jointly estimated per-frame depth scales accommodate inconsistencies in model predictions, while a hybrid keyframe architecture and asynchronous CPU--GPU execution support estimation and model inference at different rates. These components are developed in Sec.~\ref{sec:streaming_fusion}. Finally, VIStream outputs pose estimates and a dense metric reconstruction.

\section{Feature-Free Visual-Inertial Initialization}
\label{sec:initialization}
Feature-free initialization~\citep{Zhang2026FeatureFreeInitialization} recovers metric scale and inertial states by parameterizing model-predicted geometry with scale, eliminating the reliance on sparse visual landmarks in VINS. The method combines feature-free linear initialization with nonlinear visual-inertial refinement.

\subsection{Feature-Free Linear Initialization}
\label{sec:init_linear}
\label{sec:init_geometry}
We use $N$ initialization images $\mathcal I_i$ at timestamps $t_i$, indexed by $i=0,\ldots,N-1$. We sample $K$ predicted points from each image and index the selected points by $k=1,\ldots,K$. To combine the predicted geometry with inertial measurements, we introduce a common metric scale $s$ and express the sampled points in the first IMU frame $I_0$ using the camera-IMU extrinsics $\{{}^{I}_{C}\mathbf R,{}^{I}\mathbf p_C\}$:
\begingroup

\begin{equation}
    {}^{I_0}\mathbf{p}_{o_{i,k}}
      =s\,{}^{I}_{C}\mathbf{R}\,{}^{C_0}\bar{\mathbf{p}}_{o_{i,k}}
       +{}^{I}\mathbf{p}_{C}.   
    \label{eq:init_scaled_geometry}
\end{equation}
\endgroup

Expressing the propagation model in Eq.~\eqref{eq:imu_propagation} in the reference frame $I_0$ gives
\begingroup

\begin{equation}
    \begin{aligned}
    {}^{I_0}_{I_i}\mathbf R
       &={}^{I_0}_{I_i}\Delta\mathbf R,\\
    {}^{I_0}\mathbf p_{I_i}
       &={}^{I_0}\mathbf v_{I_0}\Delta t_{0,i}-\tfrac12{}^{I_0}\mathbf g\Delta t_{0,i}^2
        +{}^{I_0}\Delta\mathbf p_{I_i}.
    \end{aligned}
    \label{eq:init_imu_position}
\end{equation}
\endgroup

For normalized image coordinates $\mathbf{z}_{i,k}=[u_{i,k},v_{i,k}]^{\mathsf T}$, define
\begingroup

\begin{equation}
    \mathbf{B}_{i,k}=
    \begin{bmatrix}1&0&-u_{i,k}\\0&1&-v_{i,k}\end{bmatrix},
    \qquad
    \mathbf{H}_{i,k}
      =\mathbf{B}_{i,k}\,{}^{C}_{I}\mathbf{R}\,{}^{I_i}_{I_0}\mathbf{R}.
    \label{eq:init_bearing_matrix}
\end{equation}
\endgroup
Substituting~\eqref{eq:init_scaled_geometry} and~\eqref{eq:init_imu_position} into the noise-free bearing constraint gives
\begingroup

\begin{align}
    \mathbf{A}_{i,k}\mathbf{y}
      &=\mathbf{b}_{i,k}, \notag\\
    \mathbf{y}
      &=\begin{bmatrix}
          s&({}^{I_0}\mathbf{v}_{I_0})^{\mathsf T}&({}^{I_0}\mathbf{g})^{\mathsf T}
        \end{bmatrix}^{\mathsf T}, \notag\\
    \mathbf{A}_{i,k}
      &=\mathbf{H}_{i,k}
        \begin{bmatrix}
          {}^{I}_{C}\mathbf{R}\,{}^{C_0}\bar{\mathbf{p}}_{o_{i,k}}
          &-\Delta t_{0,i}\mathbf{I}_3
          &\tfrac12\Delta t_{0,i}^2\mathbf{I}_3
        \end{bmatrix}, \notag\\
    \mathbf{b}_{i,k}
      &=\mathbf{H}_{i,k}
        \left[{}^{I_0}\Delta\mathbf{p}_{I_i}
              +({}^{I_0}_{I_i}\mathbf{R}-\mathbf{I}_3)\,{}^{I}\mathbf{p}_{C}\right].
    \label{eq:init_linear_system}
\end{align}
\endgroup
The camera-IMU translation term in $\mathbf{b}_{i,k}$ accounts for rotation of the calibrated displacement between the reference and current timestamps.

For the $K$ sampled points in image $i$, define the stacked matrices
\begingroup

\begin{equation}
    \mathbf H_i=[\mathbf H_{i,1}^{\mathsf T}\ \cdots\ \mathbf H_{i,K}^{\mathsf T}]^{\mathsf T},\quad
    \mathbf A_i=[\mathbf A_{i,1}^{\mathsf T}\ \cdots\ \mathbf A_{i,K}^{\mathsf T}]^{\mathsf T}.
    \label{eq:init_image_stacks}
\end{equation}
\endgroup
Stacking the $NK$ observations yields $\mathbf A\in\mathbb R^{2NK\times7}$ and $\mathbf b\in\mathbb R^{2NK}$. We solve the linear system by weighted least squares subject to the known gravity magnitude $\|{}^{I_0}\mathbf g\|_2=g$~\citep{Dong-Si2012Estimatorinitialization}:
\begin{equation}
    \mathbf{y}^{*}
      =\underset{\mathbf{y}:\;\|{}^{I_0}\mathbf{g}\|_2=g}{\arg\min}
        \|\mathbf{A}\mathbf{y}-\mathbf{b}\|_{\boldsymbol\Sigma}^2,
    \label{eq:init_constrained_ls}
\end{equation}
where the seven-dimensional state $\mathbf y$ defined in Eq.~\eqref{eq:init_linear_system} contains scale, initial velocity, and gravity. The squared Mahalanobis norm is defined as $\|\mathbf e\|_{\boldsymbol\Sigma}^2=\mathbf e^{\mathsf T}\boldsymbol\Sigma^{-1}\mathbf e$. The covariance $\boldsymbol\Sigma$ is determined by the prediction confidence $c_{i,k}$ defined in Eq.~\eqref{eq:model_prediction}. Each sampled point contributes two equations without introducing additional unknown states.

Since model-predicted geometry enters the linear equations directly, the system is sensitive to inaccurate points. We therefore reject invalid and low-confidence predictions, partition each image into uniform patches, and sample high-confidence points across the patches. The fixed state dimension also allows RANSAC to reject outliers effectively in the linear solve~\citep{Merrill2024Fastrobust}. For better numerical stability, each candidate uses 10 points sampled from every frame. Points whose linear residual is below a threshold are added to the candidate's inlier set, and the state is refit using that set. Algorithm~\ref{alg:init_ransac} summarizes the procedure, where $\textsc{Solve}(\mathcal{O})$ applies~\eqref{eq:init_constrained_ls} to the rows associated with point set $\mathcal{O}$. The inlier point set $\mathcal{O}_0$ is directly reused for the following visual residuals in nonlinear refinement.

\begin{algorithm}[htbp]
\small
\DontPrintSemicolon
\caption{RANSAC for Linear Initialization}
\label{alg:init_ransac}
\KwIn{System $(\mathbf{A},\mathbf{b},\boldsymbol\Sigma)$, iterations $Q$, threshold $\tau$}
\KwOut{State $\mathbf{y}^{*}$ and inlier points $\mathcal{O}_0$}
$e^{*}\leftarrow\infty$, $\mathcal{O}_0\leftarrow\varnothing$\;
\For{$q=1$ \KwTo $Q$}{
  $\mathcal{O}_{\mathrm{sub}}\leftarrow$ randomly sample 10 points per frame\;
  $\mathbf{y}\leftarrow\textsc{Solve}(\mathcal{O}_{\mathrm{sub}})$\;
  $\mathcal{O}\leftarrow\mathcal{O}_{\mathrm{sub}}\cup
    \{o_{i,k}\mid\|\mathbf{A}_{i,k}\mathbf{y}-\mathbf{b}_{i,k}\|_2<\tau\}$\;
  $\mathbf{y}\leftarrow\textsc{Solve}(\mathcal{O})$\;
  $(\mathbf A_{\mathcal O},\mathbf b_{\mathcal O})\leftarrow\text{rows of }(\mathbf A,\mathbf b)\text{ for }\mathcal O$\;
  $e\leftarrow\|\mathbf{A}_{\mathcal{O}}\mathbf{y}-\mathbf{b}_{\mathcal{O}}\|_2$\;
  \lIf{$e<e^{*}$}{$(e^{*},\mathbf{y}^{*},\mathcal{O}_0)\leftarrow(e,\mathbf{y},\mathcal{O})$}
}
\Return{$\mathbf{y}^{*},\mathcal{O}_0$}\;
\end{algorithm}

\FloatBarrier
\subsection{Rank and Identifiability Analysis}
\label{sec:init_rank}
We analyze~\eqref{eq:init_linear_system} under noiseless, geometrically consistent measurements, positive scale, and known calibration. Proofs of the following rank statements are provided in Sec.~S1 of the supplementary material.
For each non-reference image, scale, initial velocity, and gravity are coupled through a shared three-dimensional displacement, providing at most three independent constraints. The full system therefore satisfies
\begin{equation}
    \operatorname{rank}(\mathbf A)\le\min\{7,3(N-1)\},
    \label{eq:init_projected_rank_bound}
\end{equation}

\textbf{Two images.} By Eq.~\eqref{eq:init_projected_rank_bound}, a pair of images provides at most three independent constraints for the seven-dimensional state. Initial velocity and gravity remain coupled, so two images do not yield a unique initialization solution.

\textbf{Three images.} When each non-reference image provides three independent constraints, the distinct timestamps make the six velocity and gravity columns independent. Together with~\eqref{eq:init_projected_rank_bound}, this gives $\operatorname{rank}(\mathbf A_{012})=6$, where $\mathbf A_{012}$ stacks images $0,1,2$. Additional points cannot raise this rank.

The seven-dimensional state therefore retains one unresolved degree of freedom, which means that a change in scale can be compensated by joint changes in initial velocity and gravity. This ambiguity is represented by a basis vector $\mathbf n$ of the one-dimensional nullspace of $\mathbf A_{012}$, normalized to have unit scale component.
\begin{equation}
    \mathbf n=
      \begin{bmatrix}
        1&(\delta{}^{I_0}\mathbf v_{I_0})^{\mathsf T}
          &(\delta{}^{I_0}\mathbf g)^{\mathsf T}
      \end{bmatrix}^{\mathsf T},
    \qquad \mathbf A_{012}\mathbf n=\mathbf0.
    \label{eq:init_rank_null_direction}
\end{equation}
Given a gravity-consistent solution $\mathbf y^*$, all linear solutions lie on the one-dimensional family
\begin{equation}
    \mathbf y(\lambda)=\mathbf y^*+\lambda\mathbf n,
    \qquad \lambda\in\mathbb R.
    \label{eq:init_rank_solution_family}
\end{equation}
The known gravity magnitude restricts this solution family through
\begin{equation}
    \left\|{}^{I_0}\mathbf g^*+
      \lambda\,\delta{}^{I_0}\mathbf g\right\|_2^2=g^2.
    \label{eq:init_rank_gravity_family}
\end{equation}
This yields a quadratic equation in $\lambda$. The gravity constraint removes the remaining null direction from the combined Jacobian when its first-order variation along $\mathbf n$ is nonzero:
\begin{equation}
    ({}^{I_0}\mathbf g^*)^{\mathsf T}\delta{}^{I_0}\mathbf g\ne0.
    \label{eq:init_constrained_rank}
\end{equation}
Physically, this condition requires the velocity component along gravity to change between the two image intervals. It gives regular local identifiability and two distinct roots of the gravity-magnitude equation, corresponding to two locally isolated candidate states. Physical checks, such as scale positivity and consistency with initial velocity or gravity direction, can be used to obtain unique solution.

\textbf{Four or more images.} Under this observation condition, non-constant acceleration across the frames raises the rank of the linear system from six to seven. This yields a unique solution for scale, initial velocity, and gravity.

These conditions assume noise-free measurements. In practice, motion changes that are small relative to measurement noise can still produce inaccurate estimates.

\subsection{\texorpdfstring{Nonlinear}{Nonlinear} Refinement}
\label{sec:init_nonlinear}
The linear solution obtained from Eq.~\eqref{eq:init_constrained_ls} provides an initial estimate that we refine using nonlinear camera and IMU models. In the feature-free formulation, predicted 3D points are parameterized by scales rather than independent point coordinates.

\begin{figure}[t]
    \centering
    \includegraphics[width=0.8\columnwidth]{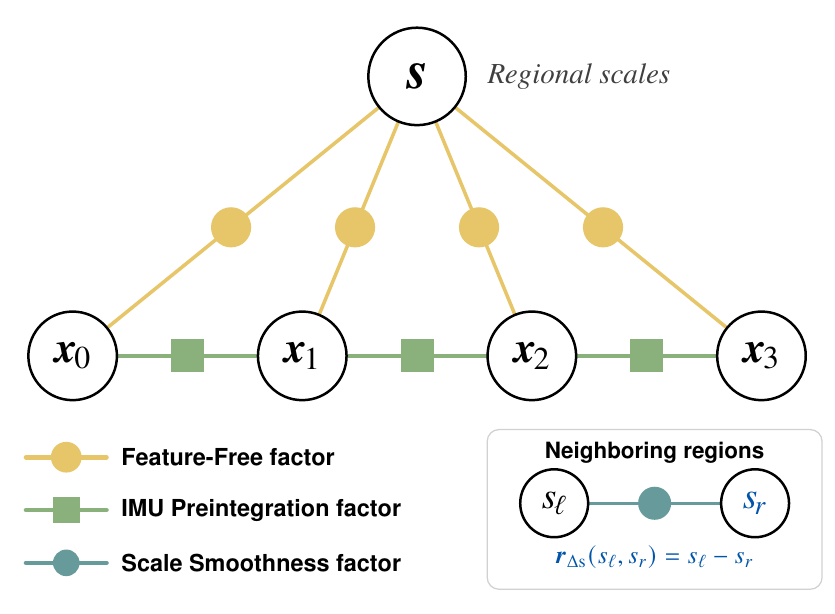}
    \caption{Schematic factor graph for nonlinear refinement over a four-frame segment. Feature-Free factors couple IMU states with regional scales through feature-free residuals, while IMU Preintegration factors connect consecutive states. Regional scales are grouped as $\mathbf{s}$ in the main graph. The inset shows the smoothness constraint between neighboring regions.}
    \label{fig:init_nonlinear_factor_graph}
\end{figure}

Model errors can produce different scale distortions in different parts of the scene. To accommodate this variation, we group the predicted 3D points by their spatial positions in the common model frame and estimate one scale $s_\ell$ shared by all points in region $\ell$. Together with the visual-inertial states, these scales form the optimization state
\begin{equation}
    \mathbf{X}=\begin{bmatrix}\mathbf{x}_0^{\mathsf T}&\cdots&\mathbf{x}_{N-1}^{\mathsf T}&\mathbf{s}^{\mathsf T}\end{bmatrix}^{\mathsf T},
    \label{eq:init_nonlinear_state}
\end{equation}
where $\mathbf{x}_i$ is the visual-inertial state defined in Eq.~\eqref{eq:vi_state}, and $\mathbf{s}$ stacks the regional scales. Figure~\ref{fig:init_nonlinear_factor_graph} summarizes the factor connections for a four-frame segment.

For a sampled pixel, the assigned regional scale converts its predicted point to metric coordinates before projection. Using the camera model in Eq.~\eqref{eq:camera_measurement}, the feature-free residual depends on the visual-inertial state and scale:
\begingroup

\begin{equation}
    \begin{aligned}
    \mathbf{r}^{C}_{i,k}(\mathbf{x}_i,s)
      =\mathbf{z}_{i,k}-\pi\!\bigl(
        {}^{C}_{I}\mathbf{T}\,{}^{I_i}_{G}\mathbf{T}{}^{G}_{I_0}\mathbf{T}\,{}^{I}_{C}\mathbf{T}
        (s\,{}^{C_0}\bar{\mathbf{p}}_{o_{i,k}})\bigr).
    \end{aligned}
    \label{eq:init_ff_reprojection}
\end{equation}
\endgroup
where the reference transform $ {}^{G}_{I_0}\mathbf{T}$ remains fixed at its linear initialization estimate. Each observation $\mathbf{z}_{i,k}$ is the source pixel of a sampled prediction in image $\mathcal{I}_i$, so the residual requires no cross-image feature correspondence. The optimization therefore contains the visual-inertial states $\{\mathbf x_i\}$ and regional scales $\mathbf s$, without separate coordinates for each point.

The objective combines the IMU preintegration residual $\mathbf r^I_{i,j}$, the feature-free reprojection residual $\mathbf r^C_{i,k}$, the smoothness residual $\mathbf r_{\Delta\mathrm{s}}(s_\ell,s_r)$ between neighboring regional scales, and the prior residual $\mathbf r_{\mathrm{pr}}$ on the first state:
\begingroup
\thinmuskip=2mu
\medmuskip=3mu
\thickmuskip=4mu

\begin{equation}
    \begin{aligned}
    \mathbf{X}^{*}&=\arg\min_{\mathbf{X}}\biggl\{
      \sum_{(i,j)\in\mathcal{E}_0}\!
        \|\mathbf{r}^{I}_{i,j}\|_{\boldsymbol{\Sigma}^{I}_{i,j}}^2
      +\sum_{o_{i,k}\in\mathcal{O}_0}\!
        \|\mathbf{r}^{C}_{i,k}\|_{\boldsymbol{\Sigma}^{C}_{i,k}}^2\\
      &\quad+\sum_{(\ell,r)\in\mathcal{N}_s}
        \|\mathbf{r}_{\Delta\mathrm{s}}(s_\ell,s_r)\|_{\boldsymbol{\Sigma}_{\ell,r}}^2
      +\|\mathbf{r}_{\mathrm{pr}}\|_{\boldsymbol{\Sigma}_{\mathrm{pr}}}^2
    \biggr\},
    \end{aligned}
    \label{eq:init_nonlinear_objective}
\end{equation}
\endgroup
where $\mathcal{E}_0$ contains consecutive frame pairs and $\mathcal{O}_0$ is the RANSAC inlier point set from linear initialization. The set $\mathcal{N}_s$ contains adjacent region pairs for the scale-smoothness constraint defined in~\eqref{eq:init_regional_scale}. The $\boldsymbol{\Sigma}$ matrices denote the corresponding residual covariances. The covariance-weighted norm follows~\eqref{eq:init_constrained_ls}. The residual $\mathbf{r}^{I}_{i,j}$ is the IMU preintegration residual~\citep{Lupton2012VisualInertialAidedNavigation,Forster2015IMUPreintegration}, and $\mathbf{r}_{\mathrm{pr}}$ is a prior on the first state that fixes its unobservable yaw and position at the linear-initialization estimate~\citep{Hesch2014ConsistencyAnalysis}.

Both the linear solve in~\eqref{eq:init_linear_system} and the bundle adjustment (BA) in~\eqref{eq:init_nonlinear_objective} use scale-parameterized predictions. Together, they form a fully feature-free visual-inertial initialization pipeline with the following advantages:
\begin{itemize}
  \item \textbf{Efficiency.} The compact formulation leads to lower computational complexity and fast convergence.
  \item \textbf{Robustness.} Being feature-free, the pipeline is inherently immune to common visual issues such as feature noise, mismatches, and insufficient parallax.
  \item \textbf{Numerical stability.} The largely reduced state dimension leads to better-conditioned BA.
\end{itemize}

During refinement, each scale is represented through an unconstrained variable $\widetilde{s}$ using the softplus parameterization~\citep{Garg2019LearningSingle}:
\begin{equation}
    s=\varepsilon+\log\!\left(\exp(\widetilde{s})+1\right),
    \qquad \varepsilon>0.
    \label{eq:init_positive_scale}
\end{equation}
This parameterization ensures $s>\varepsilon$.

We regularize scale differences between neighboring regions to discourage discontinuities in the scaled geometry:
\begingroup

\begin{equation}
    \mathbf{r}_{\Delta\mathrm{s}}(s_\ell,s_r)=s_\ell-s_r,
    \label{eq:init_regional_scale}
\end{equation}
\endgroup
where $s_\ell$ and $s_r$ are the scales of adjacent regions.

\FloatBarrier
\section{Visual-Inertial Fusion with Streaming Geometry}
\label{sec:streaming_fusion}
\begin{figure}[t]
    \centering
    \includegraphics[width=\columnwidth]{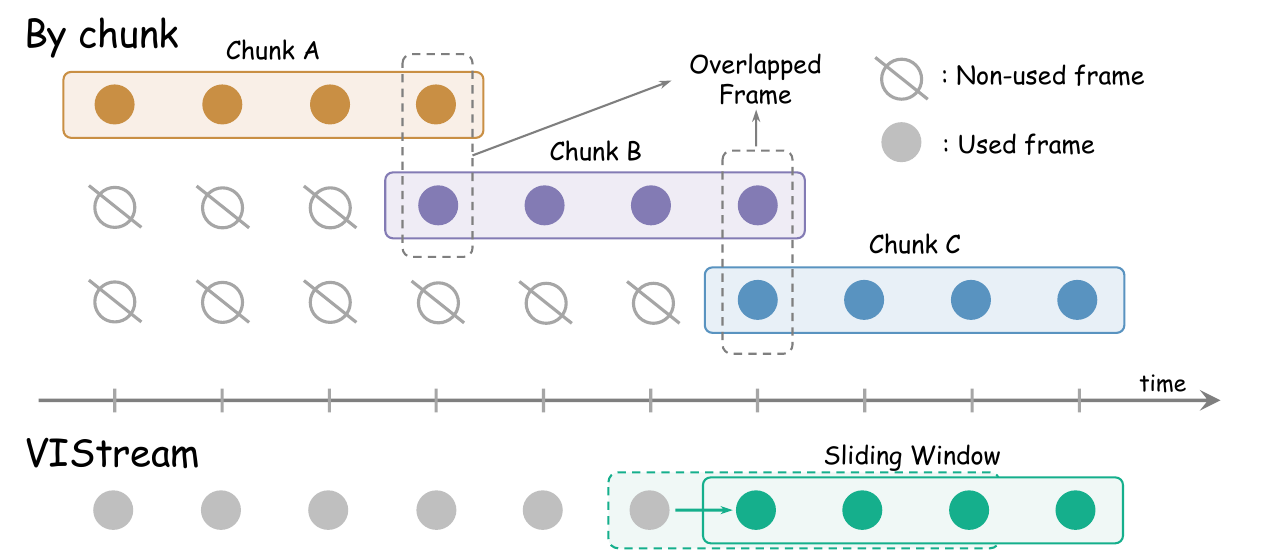}
    \caption{Comparison of chunk-based processing and VIStream. Chunk-based processing groups images into overlapping chunks, while VIStream continuously advances a sliding window over the incoming sequence.}
    \label{fig:streaming_vs_chunk}
\end{figure}

This section presents the online metric-scale reconstruction and pose estimation of VIStream, which fuse streaming 3D model predictions with visual and inertial measurements. Like SLAM systems, streaming 3D models~\citep{Cheng2026HorizonStream,Chen2026TTT3R3D,Wang2025Continuous3D} update egomotion and scene geometry online as each new image arrives. We also considered processing images in batches~\citep{Wang2025VGGTVisuala,Wang2026Pi3,Lin2025DepthAnything}, estimating metric motion and scale for each chunk independently from its IMU measurements, and then aligning the chunks through overlapping images~\citep{Maggio2025VGGTSLAM}. However, a finite chunk may lack sufficient motion excitation~\citep{Yang2019ObservabilityAnalysis}, which makes its metric alignment sensitive to measurement and prediction errors. Independently estimated scales can then disagree across adjacent chunks and even hinder their registration. Figure~\ref{fig:streaming_vs_chunk} illustrates the difference between chunk-based processing and VIStream's sliding-window estimation.

We therefore adopt the SLAM paradigm for streaming reconstruction, estimating poses and scene structure jointly. Loosely coupled systems~\citep{zhang2026scarfslam} use model geometry for mapping without feeding it back into pose estimation, leaving potentially useful geometric constraints on the poses unexploited. VIStream instead adopts a tightly coupled design that jointly optimizes visual-inertial states, tracked landmarks, and model adaptation parameters. Model-predicted geometry provides additional constraints within visual-inertial optimization, enabling robust pose estimation and streaming metric reconstruction.

We first explain how VIStream adapts to inconsistencies in streaming model predictions, then formulate the model-derived factors and joint optimization. Finally, we present the architecture for real-time estimation.

\subsection{Model Adaptation}
\label{sec:stream_adaptation}
Streaming model predictions exhibit both accumulated reference-frame drift and variation in the scale of predicted depth. We accommodate these effects within the joint estimator through shared geometric alignment and per-frame depth scales. We collect these model adaptation parameters below:
\begingroup
\begin{equation}
\mathcal A=\bigl\{\mathcal S,\{s_i^{D}\}\bigr\},
\label{eq:stream_adapter_state}
\end{equation}
\endgroup
where $\mathcal S$ collects the shared $\mathrm{Sim}(3)$ alignment parameters and $s_i^{D}$ is the depth scale of inference frame $i$. The shared alignment relates locally consistent predictions to the visual-inertial frame, while the per-frame depth scales can differ from the pose scale. These variables are optimized jointly with poses and landmarks in Sec.~\ref{sec:stream_fusion}.

\subsubsection{Shared Geometric Alignment}

\label{sec:stream_alignment}
Streaming 3D models can accumulate geometric drift over long sequences~\citep{Chen2026TTT3R3D,Cheng2026HorizonStream}, particularly in the absence of loop closure. An online reconstruction pipeline with low latency must incorporate current model predictions without waiting for future loop closures to correct this drift. Unlike the initialization in Sec.~\ref{sec:initialization}, which operates within a single short observation window, fusing streaming geometry with visual-inertial estimates over a sliding window therefore requires a way to account for accumulated model drift during online estimation.

\begin{figure}[t]
    \centering
    \includegraphics[width=\columnwidth,trim=0 340bp 0 0,clip]{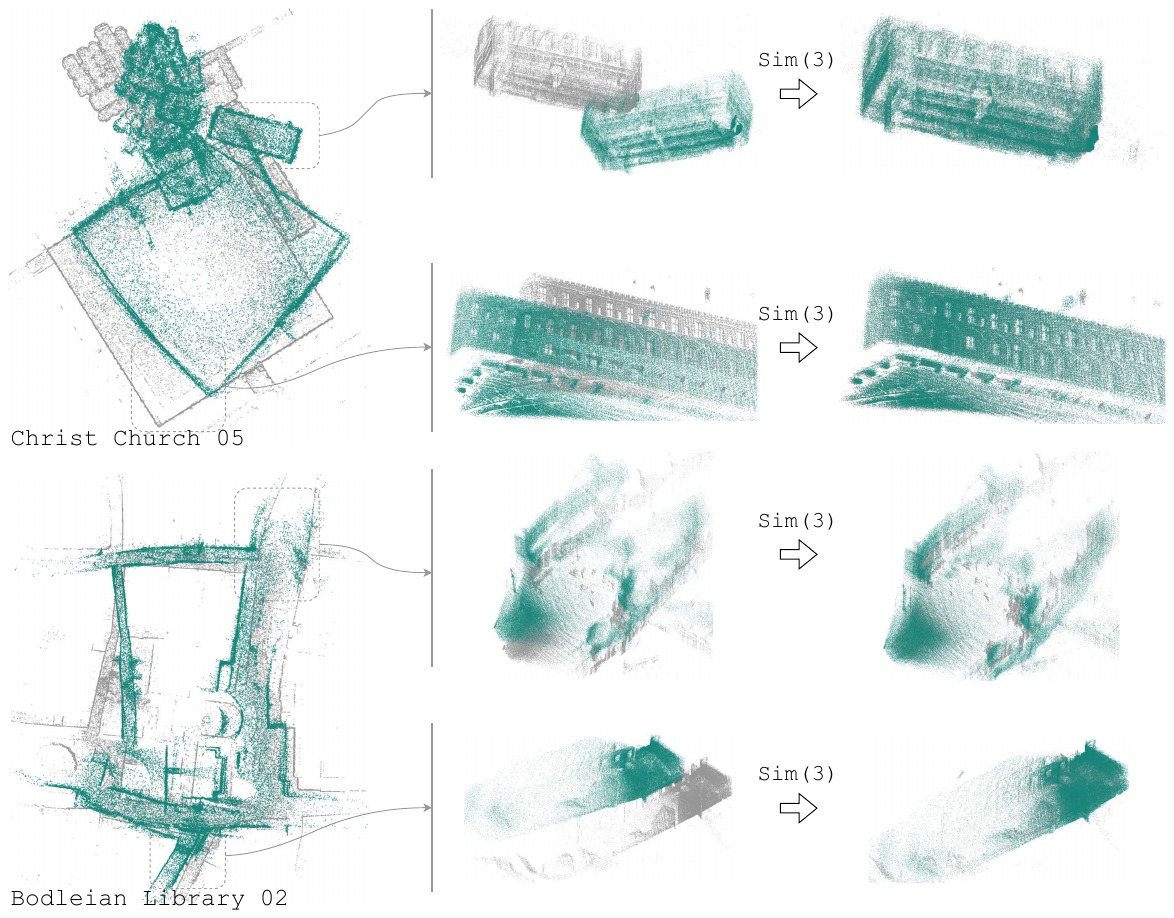}
    \caption{Global drift and local geometric consistency on Oxford Spires. Model predictions in teal are overlaid on ground-truth points obtained from terrestrial laser scanning (TLS) in gray. The full sequences (left) show accumulated misalignment. The middle and right panels show the same local segments before and after applying a $\mathrm{Sim}(3)$ transformation fitted independently to each segment offline.}
    \label{fig:shared_alignment}
\end{figure}

The model initially expresses its predictions in the first camera frame $C_0$. As geometric drift accumulates, the predictions in the current window are no longer aligned with the original reference frame $C_0$, and thus we denote their drifted reference frame by $\widetilde C_0$. Assuming that predictions within a short sliding window remain approximately geometrically consistent, we introduce a shared $\mathrm{Sim}(3)$ transformation from $\widetilde C_0$ to $C_0$ to compensate for common rotation and translation errors and align scale. Figure~\ref{fig:shared_alignment} illustrates how selected segments can be brought into closer agreement with the ground-truth geometry through local $\mathrm{Sim}(3)$ alignments despite accumulated global drift. We collect the shared alignment parameters as
\begin{equation}
    \mathcal S=\bigl\{s^{P},{}^{C_0}_{\widetilde C_0}\mathbf R,{}^{C_0}\bar{\mathbf p}_{\widetilde C_0}\bigr\}.
    \label{eq:stream_shared_state}
\end{equation}

Here, $s^{P}$ denotes the pose scale, while ${}^{C_0}_{\widetilde C_0}\mathbf R$ and ${}^{C_0}\bar{\mathbf p}_{\widetilde C_0}$ denote the shared rotation and translation from $\widetilde C_0$ to $C_0$.

As states and observations accumulate, full-history optimization becomes increasingly expensive. Sliding-window optimization with marginalization balances computational cost and estimation accuracy by eliminating states outside the window while retaining their information as a prior. In VIStream, the shared alignment needs to adapt to model drift as the window advances, and the reference pose ${}^G_{C_0}\mathbf T$ in Eq.~\eqref{eq:stream_model_reprojection} can also change under free-gauge optimization~\citep{Zhang2018ComparisonGauge,Qin2018VINSMonoRobust}. Marginalizing model-derived factors would retain their historical information at a fixed linearization point, potentially restricting alignment adaptation and introducing inconsistencies with the updated reference pose. We therefore use the following marginalization rule to construct the updated prior in Eq.~\eqref{eq:stream_objective}, where model-derived factors are discarded when their associated frames leave the window:
\begingroup

\begin{equation}
    \mathbf r_{\mathrm{marg}}=\mathcal M\!\left(\left\{\mathbf r_{\mathrm{marg}}^{\mathrm{prev}},\mathbf r^V_{i,m},\mathbf r^I_{i,j}\right\}\right),
    \label{eq:stream_marginalization}
\end{equation}
\endgroup
where $\mathcal M$ denotes the marginalization operator~\citep{Sibley2010SlidingWindow}, and $\mathbf r_{\mathrm{marg}}^{\mathrm{prev}}$ is the previous prior. The importance of the shared alignment is evaluated in the ablation study in Sec.~\ref{sec:streaming_ablation_runtime}.

\subsubsection{Per-Frame Depth-Scale Estimation}
\label{sec:stream_depth_scale}
\begin{figure}[t]
\centering
\includegraphics[width=\columnwidth]{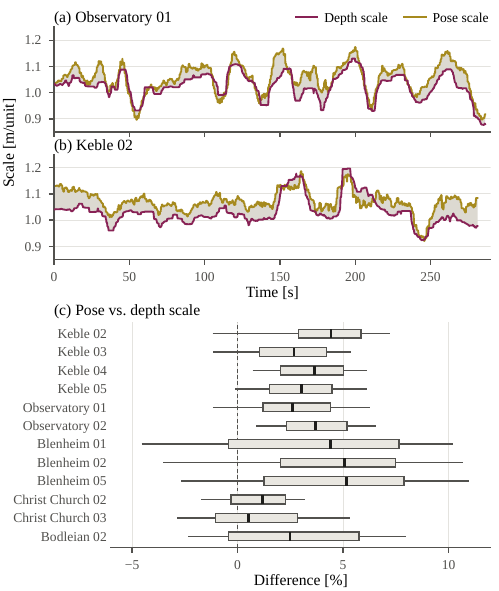}
\caption{Pose scale $s^P$ and depth scale $s^D$ of the streaming model, HorizonStream~\citep{Cheng2026HorizonStream}, on Oxford Spires dataset. Pose scale is estimated from the ratio of ground-truth to predicted travel distance, and depth scale from the ratio of ground-truth to predicted depth. Panels (a) and (b) show their temporal variation in two sessions. Panel (c) summarizes the scale difference $100\ln(s^P/s^D)$, with medians, interquartile ranges, and 10th--90th percentiles.}
\label{fig:pose_depth_scales}
\end{figure}

Although feed-forward 3D models~\citep{Wang2025VGGTVisuala,Wang2026Pi3} are trained to predict camera poses and depth at a unified scale, we observe discrepancies between their scales in practice. Figure~\ref{fig:pose_depth_scales} shows that the two scales vary together, but their difference changes within a sequence. Shared alignment compensates for common rotation and translation errors, but it cannot account for differences between the metric scales of predicted camera displacement and the depth. We therefore estimate a scale for each inference frame's depth map using metric landmark depths, as formulated in Sec.~\ref{sec:stream_fusion}. This allows frame-specific scale correction while preserving the relative depth structure within each frame.

To encourage agreement between each depth scale and the shared pose scale, we introduce the Pose--Depth Scale Consistency factor
\begingroup
\begin{equation}
r_i^{\mathrm{link}}(s_i^{D},s^{P})=\ln\!\left(s_i^{D}/s^{P}\right).
\label{eq:stream_depth_link}
\end{equation}
\endgroup

To regularize frame-to-frame scale variation, we introduce the Temporal Depth-Scale Consistency factor
\begingroup
\begin{equation}
r_{i,j}^{\mathrm{smooth}}(s_i^{D},s_j^{D})=\ln\!\left(s_j^{D}/s_i^{D}\right),
\label{eq:stream_depth_smoothness}
\end{equation}
\endgroup
where $i$ and $j$ index temporally adjacent inference frames with depth-scale states in the window.

\subsection{Geometric Fusion via Graph Optimization}
\label{sec:stream_fusion}

To exploit dense geometric structure, we propose a formulation that brings the points and egomotion predicted by streaming 3D models directly into visual-inertial optimization. The proposed model-derived factors connect these predictions to estimated poses and tracked landmarks, to make it serve as an additional observation source. The joint state collects the visual-inertial states $\mathbf x_i$ defined in Eq.~\eqref{eq:vi_state}, landmark positions, and the model adaptation parameters $\mathcal A$:
\begin{equation}
    \mathcal X=\bigl\{\{\mathbf x_i\},\{{}^G\mathbf p_{f_m}\},\mathcal A\bigr\}.
    \label{eq:stream_state}
\end{equation}

Here, $\mathcal A$ collects the shared alignment parameters and per-frame depth scales defined in Eq.~\eqref{eq:stream_adapter_state}.

\subsubsection{Model-Derived Factors}
\label{sec:stream_constraints}
\leavevmode\par
\textbf{Feature-Free factor.} To constrain the poses and shared alignment, we project each predicted 3D point into its source image after alignment and compare its projection with the source pixel. Using the shared alignment parameters in Eq.~\eqref{eq:stream_shared_state} and the camera model in Eq.~\eqref{eq:camera_measurement}, we extend the feature-free residual in Eq.~\eqref{eq:init_ff_reprojection} to
\begingroup
\thinmuskip=2mu
\medmuskip=3mu
\thickmuskip=4mu
\begingroup

\begin{equation}
\begin{aligned}
\mathbf r^C_{i,k}(\mathbf x_i,\mathcal S)
={}&\mathbf z_{i,k}-\pi\Bigl(
{}^C_I\mathbf T\,{}^{I_i}_G\mathbf T\,{}^G_{C_0}\mathbf T\\
&\quad s^P\bigl(
{}^{C_0}_{\widetilde C_0}\mathbf R\,
{}^{\widetilde C_0}\bar{\mathbf p}_{o_{i,k}}
+{}^{C_0}\bar{\mathbf p}_{\widetilde C_0}
\bigr)\Bigr).
\end{aligned}
\label{eq:stream_model_reprojection}
\end{equation}
\endgroup
\endgroup

\textbf{Depth Constraint factor.} To recover the metric scale of each predicted depth map, we use tracked landmarks as geometric anchors. The proposed factor constrains the scaled depth prediction at each tracked feature location to agree with the corresponding landmark depth in the observing camera frame, allowing each depth scale to be estimated jointly with poses and landmarks.

Here, $[{}^{C_i}\mathbf p_{f_m}]_z$ denotes the depth of the $m$-th landmark in frame $i$, computed from the estimated pose and landmark position using Eq.~\eqref{eq:camera_measurement}. The corresponding predicted depth, $\mathcal B_m(\bar D_i)$, is bilinearly interpolated at the tracked feature location. We define the Depth Constraint residual as
\begingroup
\begin{equation}
r^D_{i,m}(\mathbf x_i,{}^G\mathbf p_{f_m},s_i^{D})
=\ln\!\left(\frac{[{}^{C_i}\mathbf p_{f_m}]_z}{s_i^{D}\mathcal B_m(\bar D_i)}\right).
\label{eq:stream_point_consistency}
\end{equation}
\endgroup
The logarithm measures relative rather than absolute depth error. A landmark observed in multiple inference frames can constrain their depth scales.

\textbf{Pose Constraint factor.} Predicted camera displacement provides a motion-based constraint on the shared scale $s^{P}$ also used by the Feature-Free factor. Inspired by IMU preintegration~\citep{Forster2015IMUPreintegration}, we compare displacements in the source camera frame, making this constraint invariant to changes in global position and yaw.

Let ${}^{C_0}\bar{\mathbf p}_{C_i}$ denote the model-predicted camera positions in model units, and let ${}^{C_i}_{C_0}\widehat{\mathbf R}$ denote the model-predicted rotation from $C_0$ to $C_i$. For two frames $i$ and $j$ with model-predicted poses, we compare the estimated and predicted displacements in model units:
\begingroup

\begin{equation}
    \begin{aligned}
    \mathbf r^P_{i,j}(\mathbf x_i,\mathbf x_j,s^{P})
      =\frac{1}{s^{P}}{}^{C_i}_G\mathbf R
        &\left({}^G\mathbf p_{C_j}-{}^G\mathbf p_{C_i}\right)\\
       -{}^{C_i}_{C_0}\widehat{\mathbf R}
        &\left({}^{C_0}\bar{\mathbf p}_{C_j}-{}^{C_0}\bar{\mathbf p}_{C_i}\right).
    \end{aligned}
    \label{eq:stream_model_displacement}
\end{equation}
\endgroup
We choose the reciprocal pose scale $1/s^P$ to express the estimated displacement to keep numerical stability.

\subsubsection{Joint Optimization}
\label{sec:stream_optimization}
We jointly optimize the visual-inertial states, landmark positions, and model adaptation parameters within a sliding window. Alongside the proposed model-derived factors, tracked features provide reprojection constraints between poses and landmarks. The Reprojection residual is defined as
\begingroup

\begin{equation}
    \mathbf r^V_{i,m}(\mathbf x_i,{}^G\mathbf p_{f_m})
      =\mathbf z_{i,m}-\pi\!\left(
        {}^C_I\mathbf T\,{}^{I_i}_G\mathbf T
        ({}^G\mathbf p_{f_m})\right).
    \label{eq:stream_feature_reprojection}
\end{equation}
\endgroup
We combine the Feature-Free, Depth Constraint, and Pose Constraint residuals in Eqs.~\eqref{eq:stream_model_reprojection}, \eqref{eq:stream_point_consistency}, and~\eqref{eq:stream_model_displacement}, respectively, with feature reprojection in Eq.~\eqref{eq:stream_feature_reprojection}, IMU preintegration as used in Eq.~\eqref{eq:init_nonlinear_objective}, and the marginalization prior in Eq.~\eqref{eq:stream_marginalization}. The Pose--Depth Scale Consistency and Temporal Depth-Scale Consistency factors in Eqs.~\eqref{eq:stream_depth_link} and~\eqref{eq:stream_depth_smoothness} regularize the per-frame depth scales. The joint optimization objective is
\begin{equation}
\begin{aligned}
\mathcal X^*={}&\arg\min_{\mathcal X}\ \biggl\{
\|\mathbf r_{\mathrm{marg}}\|_2^2
+\sum_{(i,j)\in\mathcal E}\|\mathbf r^I_{i,j}\|_{\boldsymbol\Sigma^I_{i,j}}^2\\
&+\sum_{(i,m)\in\mathcal F}\|\mathbf r^V_{i,m}\|_{\boldsymbol\Sigma^V_{i,m}}^2
+\sum_{o_{i,k}\in\mathcal O}\|\mathbf r^C_{i,k}\|_{\boldsymbol\Sigma^C_{i,k}}^2\\
&+\sum_{(i,j)\in\mathcal E_p}\|\mathbf r^P_{i,j}\|_{\boldsymbol\Sigma^P_{i,j}}^2
+\sum_{(i,m)\in\mathcal F}\|r^D_{i,m}\|_{\boldsymbol\Sigma^D}^2\\
&+\sum_i\|r_i^{\mathrm{link}}\|_{\boldsymbol\Sigma^{\mathrm{link}}}^2
+\sum_{(i,j)}\|r_{i,j}^{\mathrm{smooth}}\|_{\boldsymbol\Sigma^{\mathrm{smooth}}}^2
\biggr\}.
\label{eq:stream_objective}
\end{aligned}
\end{equation}

\begin{figure}[t]
    \centering
    \includegraphics[width=\columnwidth]{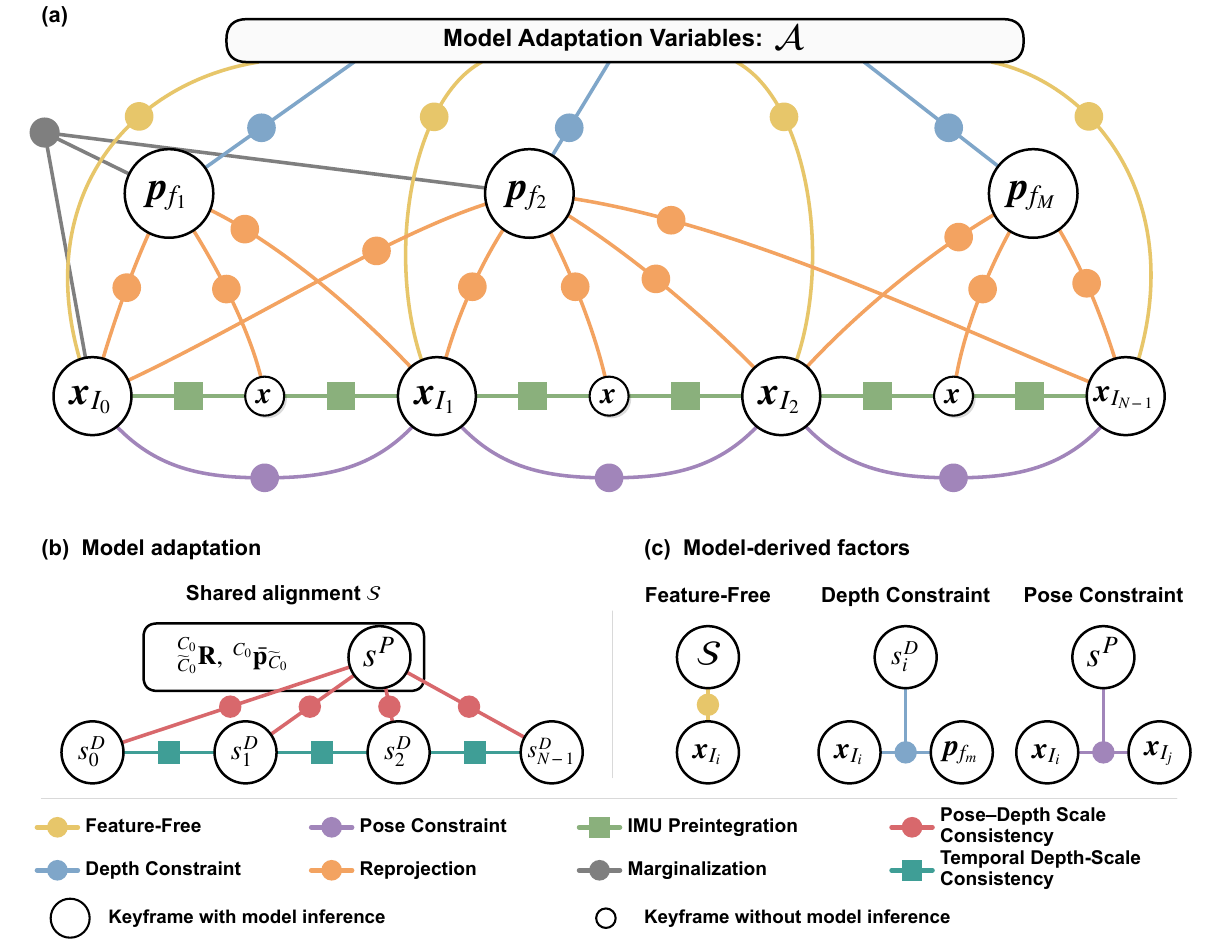}
    \caption{VIStream factor graph. (a) The top box groups the model adaptation variables $\mathcal A$. Large and small circles in the state row represent keyframes with and without model inference, respectively. (b) The model adaptation variables $\mathcal A$ comprise the shared alignment $\mathcal S$ and the per-frame depth scales. Pose--Depth Scale Consistency factors connect each depth scale to the shared pose scale $s^{P}$, and Temporal Depth-Scale Consistency factors connect consecutive depth scales. (c) The three local graphs show the variables connected by the Feature-Free, Depth Constraint, and Pose Constraint factors, respectively.}
    \label{fig:hybrid_factor_graph}
\end{figure}

Here, $\mathcal E$ contains the IMU-connected state pairs, $\mathcal F$ the tracked-feature observations, $\mathcal O$ the sampled 3D points predicted by the model, and $\mathcal E_p$ the model-pose pairs. The covariance-weighted norms follow Eq.~\eqref{eq:init_constrained_ls}, with scalar variances $\boldsymbol\Sigma^D$, $\boldsymbol\Sigma^{\mathrm{link}}$, and $\boldsymbol\Sigma^{\mathrm{smooth}}$ for the three depth-related residuals. Figure~\ref{fig:hybrid_factor_graph} illustrates the resulting factor graph.

\subsection{Real-Time Streaming Estimation}
\label{sec:stream_updates}
Real-time performance is essential for our online reconstruction system, yet both model inference and graph optimization are computationally demanding. Careful system design is therefore required to sustain real-time estimation. Thus, we restrict model inference to selected keyframes and overlap GPU inference with CPU-based graph optimization. To reduce the landmark state dimension, we use a fixed bearing and optimize one inverse depth per landmark~\citep{Civera2008InverseDepth,Qin2018VINSMonoRobust}. For a landmark anchored in $C_i$, its normalized observation $\mathbf z_{i,m}=[u_{i,m},v_{i,m}]^{\mathsf T}$ is held fixed, and its position is recovered as
\begingroup

\begin{equation}
    {}^{C_i}\mathbf p_{f_m}=\frac{1}{\rho_m}[u_{i,m},v_{i,m},1]^{\mathsf T},
    \label{eq:stream_inverse_depth}
\end{equation}
\endgroup
where $\rho_m$ is the inverse $z$-depth in the anchor camera frame $C_i$. The reduced state dimension significantly decreases the time required for the marginalization step in Eq.~\eqref{eq:stream_marginalization}.

\subsubsection{Hybrid Architecture}
\label{sec:stream_hybrid}
Given the latency of model inference, generating predictions at the rate of visual feature tracking is impractical. Reducing the number of optimized frames in tracking to match the inference rate would leave intermediate visual observations unused. We therefore adopt a hybrid architecture that processes every keyframe~\citep{Leutenegger2014KeyframeBasedVisualInertial, Qin2018VINSMonoRobust} in the estimator while performing model inference on a subset of keyframes. As illustrated in Figure~\ref{fig:hybrid_factor_graph}(a), large and small circles in the state row represent keyframes with and without model inference, respectively. Frames with inference receive model-derived factors in addition to feature reprojection. Both types are connected by IMU Preintegration factors, so state estimation continues between model updates.

\subsubsection{CPU/GPU Parallelism}
\label{sec:stream_parallelism}
Although optimization-based SLAM systems~\citep{Leutenegger2014KeyframeBasedVisualInertial,Qin2018VINSMonoRobust,Stumberg2022DMVIODelayed,Campos2021ORBSLAM3} demonstrate real-time performance, each update still requires iterative optimization. Even when inference runs less frequently, waiting synchronously for each prediction interrupts visual-inertial estimation. However, these two workloads map naturally onto different processors. Graph optimization runs on the CPU, whereas model inference runs on the GPU.

\begin{figure}[t]
\centering
\includegraphics[width=\columnwidth]{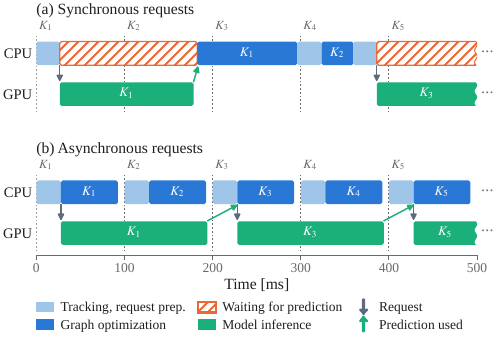}
\caption{Synchronous and asynchronous execution with a 10\,Hz optimization target. The illustration uses mean module runtimes measured on Oxford Spires, with keyframes arriving every 100\,ms and model requests scheduled on alternate keyframes. Synchronous requests block the estimator, whereas asynchronous requests allow optimization to continue and predictions to enter a later update, as indicated by the arrows.}
\label{fig:runtime_timeline}
\end{figure}

We exploit this separation by executing the CPU and GPU workloads in parallel~\citep{jia2026unilabheterogeneousarchitecturerobot}. The estimator issues an inference request and continues updating with tracked features and IMU measurements, then incorporates the prediction at a later update if it still applies to the current window. Figure~\ref{fig:runtime_timeline} compares this asynchronous execution with the synchronous alternative in which the estimator waits for each prediction, and Sec.~\ref{sec:streaming_runtime} reports the measured runtime.

\section{Implementation}
\label{sec:implementation_details}
VIStream is implemented in ROS, with separate nodes for visual-inertial estimation and feed-forward model inference. The nodes exchange timestamped images and predictions through ROS messages. The system accepts different feed-forward backbones that provide the geometry required by our formulation. We use HorizonStream~\citep{Cheng2026HorizonStream} with its pretrained weights as our default streaming 3D model.

At startup, the streaming model processes a warm-up window of $N$ images to establish its geometric context. We reuse the predicted geometry and synchronized IMU measurements from this window for visual-inertial initialization, avoiding a separate set of inference requests. The window length follows the backbone's warm-up configuration. After initialization, each inference request processes one new image. The estimator maintains a sliding window of 10 states and performs optimization at 10\,Hz. Model inference runs asynchronously, with its rate limited according to the available computational resources. 

For each inference frame $i$ with an estimated depth scale $s_i^D$, we backproject the scaled depth map into 3D points and transform them into the global frame using the estimated pose. The resulting point cloud is
\begin{equation}
    \mathcal P_i^G=\left\{{}^G_{I_i}\mathbf T\,{}^I_C\mathbf T\!\left(s_i^{D}\bar D_i(k)\begin{bmatrix}\mathbf z_{i,k}\\1\end{bmatrix}\right)\,\middle|\,k\in\Omega_i\right\}.
    \label{eq:dense_reconstruction}
\end{equation}
Here, $\mathbf z_{i,k}$ is the normalized image coordinate used in Eq.~\eqref{eq:stream_model_reprojection}, $\bar D_i(k)$ is the predicted depth at pixel $k$, and ${}^G_{I_i}\mathbf T$ is the IMU pose estimated from Eq.~\eqref{eq:stream_objective}. The point clouds $\mathcal P_i^G$ are accumulated in the global frame to form the reconstruction.

\section{Experimental Evaluation of Initialization}
\label{sec:initialization_evaluation}
To evaluate the accuracy and robustness of the proposed feature-free initialization, we compare it with existing initializers in terms of state estimation error, initialization success rate, sensory data requirements, and subsequent visual-inertial tracking accuracy.

\begin{table*}[!htbp]
\centering
\caption{Linear initialization on EuRoC: gravity direction error ($^\circ$) / initial velocity error (m/s) ($\downarrow$).}

\label{tab:euroc_linear}
\begingroup\small
\setlength{\tabcolsep}{2pt}
\renewcommand{\arraystretch}{1.1}
\begin{NiceTabularX}{\textwidth}{@{}l*{7}{>{\centering\arraybackslash}X}@{}}
\CodeBefore
  \rowcolor{blue!5}{7}
\Body
\toprule
Algorithm & V1\_01 & V1\_02 & V1\_03 & V2\_01 & V2\_02 & V2\_03 & Average \\
\midrule
Dong-Si & 2.42 / 0.43 & 10.29 / 0.75 & 7.54 / 0.79 & 2.53 / 0.33 & 7.41 / 0.58 & 7.11 / 0.63 & 6.22 / 0.59 \\
Dep.(AB) & 2.37 / 0.40 & 4.60 / 0.85 & 5.33 / 0.85 & 1.85 / 0.48 & 4.15 / 0.60 & 4.73 / 0.75 & 3.84 / 0.66 \\
sqrtVINS & 2.59 / 0.24 & 3.88 / 0.63 & 5.42 / 0.50 & 4.39 / 0.29 & 6.60 / 0.51 & 1.56 / 0.21 & 4.07 / \textbf{0.40} \\
DRT & 2.28 / 0.29 & 4.10 / 0.60 & 6.68 / 0.52 & 1.91 / 0.21 & 3.83 / 0.31 & 3.09 / 0.51 & 3.65 / 0.41 \\
Ours w/o RANSAC & 2.05 / 0.37 & 3.12 / 0.82 & 6.37 / 0.74 & 2.02 / 0.35 & 4.42 / 0.63 & 3.47 / 0.54 & 3.58 / 0.58 \\
Ours & 2.27 / 0.40 & 3.17 / 0.81 & 6.11 / 0.70 & 2.01 / 0.35 & 3.99 / 0.47 & 3.71 / 0.65 & \textbf{3.54} / 0.56 \\
\bottomrule
\end{NiceTabularX}
\endgroup

\end{table*}

\begin{table*}[!htbp]
\centering
\caption{Initialization and subsequent tracking on EuRoC using five keyframes in a 0.5\,s initialization window.}

\label{tab:euroc_summary}
\begingroup\small
\setlength{\tabcolsep}{2pt}
\renewcommand{\arraystretch}{1.1}
\begin{NiceTabular*}{\textwidth}{@{}l@{\extracolsep{\fill}}cccccc@{}}[create-medium-nodes]
\CodeBefore[create-cell-nodes]
  \MethodColumnShade{1}{7}
\Body
\toprule
 & Dong-Si & Dep.(AB) & Dep.(Const.) & sqrtVINS & DRT & Ours~(FF) \\
\midrule
Win. ATE $\downarrow$ & 1.47/0.024 & 1.25/\textbf{0.020} & \textbf{1.20}/0.026 & \textbf{1.20}/0.022 & 1.52/0.031 & 3.53/0.034 \\
Traj. ATE $\downarrow$ & 4.30/0.078 & 4.07/0.087 & 4.01/0.079 & 3.48/0.082 & 4.44/0.095 & \textbf{3.14}/\textbf{0.073} \\
$T_{\mathrm{tot}}$ $\downarrow$ & 2.48 & 2.87 & 3.30 & 1.09 & \textbf{1.07} & 1.19 \\
$SR$ $\uparrow$ & 67.2 & 67.2 & 76.6 & 73.4 & 75.0 & \textbf{81.2} \\
\bottomrule
\end{NiceTabular*}
\endgroup
\par\vspace{3pt}\parbox{\textwidth}{\scriptsize ATE: $^\circ$/m \quad $T_{\mathrm{tot}}$: s \quad $SR$: \%.}

\end{table*}

\subsection{Experimental Setup}
\paragraph{Datasets.}
We evaluate initialization on EuRoC MAV~\citep{Burri2016EuRoCmicro}, TUM-VI~\citep{Schubert2018TUMVI}, and a self-collected dataset. We use the six EuRoC sequences listed in Table~\ref{tab:euroc_linear} and the six TUM-VI room sequences with motion-capture ground truth. For TUM-VI, we rectify the fisheye images and crop their field of view before VGGT inference.

\paragraph{Evaluation Protocols.}
Following~\citet{Merrill2024Fastrobust}, we divide each public benchmark sequence into 10\,s segments and average the results across segments. Within each segment, the default initializer uses five keyframes spanning 0.5\,s. We then track with VINS for the remainder of the segment.

For gravity direction error, let $\mathbf e_z=[0,0,1]^{\mathsf T}$ denote the unit gravity direction in $G$. The estimated and ground-truth rotations give the directions $\widehat{\mathbf u}_g=({}^{G}_{I_0}\widehat{\mathbf R})^{\mathsf T}\mathbf e_z$ and $\mathbf u_g^{\mathrm{gt}}=({}^{G}_{I_0}\mathbf R^{\mathrm{gt}})^{\mathsf T}\mathbf e_z$, both expressed in the initial IMU frame $I_0$. Their angular difference is
\begin{equation}
    e_g=\arccos\!\left(\frac{\widehat{\mathbf u}_g^{\mathsf T}\mathbf u_g^{\mathrm{gt}}}{\|\widehat{\mathbf u}_g\|\,\|\mathbf u_g^{\mathrm{gt}}\|}\right).
    \label{eq:initialization_gravity_error}
\end{equation}
The angle $e_g$, reported in degrees, measures how accurately the initializer recovers the gravity direction independently of its magnitude.

We compare the initial velocity estimate with ground truth and report the error in metres per second. To distinguish the accuracy of the initial poses from their suitability for tracking, we report absolute trajectory error (ATE)~\citep{Zhang2018TutorialQuantitative} over the initialization interval (Win.\ ATE) and over the 10\,s evaluation window (Traj.\ ATE). Each entry gives rotational error in degrees followed by translational error in metres.

We measure how much sensory data initialization requires by recording the time span $T_{\mathrm{tot}}$ from the first attempt until initialization succeeds. The success rate, denoted SR, also accounts for subsequent tracking. An evaluation window counts as successful if initialization converges, the estimator recovers the state covariance, and the position ATE over the window is below 0.5\,m. This last requirement rules out solutions that converge but do not support accurate tracking and makes the criterion stricter than that of~\citet{Merrill2024Fastrobust}.

To assess the metric scale recovered for the predicted geometry, we report the relative error in the estimated point-cloud scale as a percentage. The scale used for evaluation is computed by dividing the predicted translation displacement by the ground-truth displacement.

\paragraph{Baselines.}
The comparison includes the following initialization methods:
\begin{enumerate}[label=(\arabic*)]
  \item \textbf{Dong-Si}~\citep{Dong-Si2012Estimatorinitialization}: The default OpenVINS initializer, combining linear initialization with feature-based nonlinear refinement.
  \item \textbf{Dep.(Const.)}~\citep{Zhou2022LearnedMonocular}: Learned monocular depth-aided initialization with a Dong-Si initial guess.
  \item \textbf{Dep.(AB)}: The initializer of~\citet{Merrill2024Fastrobust}.
  \item \textbf{LC}: The loosely coupled method of~\citet{Qin2018VINSMonoRobust} aligns camera and preintegrated IMU trajectories, followed by feature-based nonlinear refinement.
  \item \textbf{sqrtVINS}: The initializer of~\citet{Peng2025sqrtmathbfVINS}.
  \item \textbf{DRT}: The initializer of~\citet{He2023RotationTranslationDecoupledSolution}, which decouples rotation and translation.
\end{enumerate}
Since Dep.(Const.) and Dep.(AB) have no publicly available source code, we reimplement them based on their respective papers. The feature-free method, denoted \textbf{Ours~(FF)}, uses the linear formulation of~\eqref{eq:init_linear_system} followed by the nonlinear refinement of~\eqref{eq:init_nonlinear_objective}.

All methods use the same OpenVINS estimator~\citep{Geneva2020OpenVINSResearch} and chi-square tests to screen initialization results. VGGT~\citep{Wang2025VGGTVisuala} supplies the camera poses used by \textbf{LC} and the depth estimates used by \textbf{Dep.(Const.)} and \textbf{Dep.(AB)}. Because VGGT normalizes scale, we omit the depth-factor shift constraint in \textbf{Dep.(Const.)}. Inference on five images takes approximately 0.24\,s on an RTX 6000 Ada GPU.

\subsection{Evaluation on Public Benchmarks}
On EuRoC, the short initialization windows provide little parallax and limited IMU excitation, making state recovery challenging. \textbf{LC} does not converge at this window length and is therefore omitted from the comparison.

Table~\ref{tab:euroc_linear} shows that the feature-free linear solution has the lowest mean gravity direction error on EuRoC. Its mean initial velocity error is also lower than those of Dong-Si and Dep.(AB). This advantage varies by sequence. On V1\_03, where motion blur affects the images, our linear solution has its largest gravity direction error among the six sequences. RANSAC changes the mean errors only slightly.
Accuracy within the initialization window alone does not establish that the recovered state will support tracking. We therefore follow each successful initialization through the rest of the evaluation window. In Table~\ref{tab:euroc_summary}, our initializer succeeds in 81.2\% of windows and gives the lowest mean rotational and translational tracking errors. It requires 1.19\,s of sensory data on average, comparable to sqrtVINS and DRT.

\begin{table*}[!htbp]
\centering
\caption{Linear initialization on TUM-VI: gravity direction error ($^\circ$) / initial velocity error (m/s) ($\downarrow$).}

\label{tab:tumvi_linear}
\begingroup\small
\setlength{\tabcolsep}{2pt}
\renewcommand{\arraystretch}{1.1}
\begin{NiceTabularX}{\textwidth}{@{}l*{7}{>{\centering\arraybackslash}X}@{}}
\CodeBefore
  \rowcolor{blue!5}{5}
\Body
\toprule
Algorithm & room1 & room2 & room3 & room4 & room5 & room6 & Average \\
\midrule
Dong-Si & 8.39 / 0.87 & 4.99 / 0.84 & 3.56 / 0.56 & 5.77 / 0.53 & 12.60 / 1.05 & 4.61 / 0.38 & 6.65 / 0.71 \\
Dep.(AB) & 6.72 / 0.67 & 2.75 / 0.72 & 3.14 / 0.68 & 5.07 / 0.55 & 4.33 / 0.37 & 1.78 / 0.38 & 3.96 / 0.56 \\
Ours w/o RANSAC & 3.35 / 0.32 & 3.23 / 0.49 & 2.92 / 0.55 & 2.60 / 0.33 & 3.84 / 0.26 & 1.95 / 0.41 & 2.99 / \textbf{0.39} \\
Ours & 3.57 / 0.33 & 3.22 / 0.48 & 2.86 / 0.55 & 2.45 / 0.31 & 3.77 / 0.28 & 1.95 / 0.41 & \textbf{2.97 / 0.39} \\
\bottomrule
\end{NiceTabularX}
\endgroup

\end{table*}

\begin{table}[!htbp]
\centering
\caption{Initialization and subsequent tracking on TUM-VI using five keyframes in a 0.5\,s initialization window.}
\label{tab:tumvi_summary}

\begingroup\small
\setlength{\tabcolsep}{2pt}
\renewcommand{\arraystretch}{1.1}
\begin{NiceTabular*}{\columnwidth}{@{}l@{\extracolsep{\fill}}cccc@{}}[create-medium-nodes]
\CodeBefore[create-cell-nodes]
  \MethodColumnShade{1}{5}
\Body
\toprule
 & Dong-Si & Dep.(AB) & Dep.(Const.) & Ours~(FF) \\
\midrule
Win. ATE $\downarrow$ & 1.14/0.024 & \textbf{1.11}/\textbf{0.021} & 1.14/0.031 & 3.22/0.067 \\
Traj. ATE $\downarrow$ & \textbf{1.59}/\textbf{0.022} & 1.67/\textbf{0.022} & 2.18/0.045 & 2.10/0.068 \\
$T_{\mathrm{tot}}$ $\downarrow$ & 2.87 & 3.63 & 4.66 & \textbf{1.10} \\
$SR$ $\uparrow$ & 74.7 & 82.7 & 78.7 & \textbf{94.7} \\
\bottomrule
\end{NiceTabular*}
\endgroup
\par\vspace{3pt}\parbox{\columnwidth}{\scriptsize ATE: $^\circ$/m \quad $T_{\mathrm{tot}}$: s \quad $SR$: \%.}

\end{table}

On TUM-VI, the feature-free linear solution reduces mean gravity direction error by about a quarter relative to Dep.(AB), as shown in Table~\ref{tab:tumvi_linear}. Table~\ref{tab:tumvi_summary} shows that our initializer achieves the highest success rate of 94.7\% and requires the shortest span of sensory data, averaging 1.1\,s.

\begin{figure}[!htbp]
\centering
\includegraphics[width=1\columnwidth]{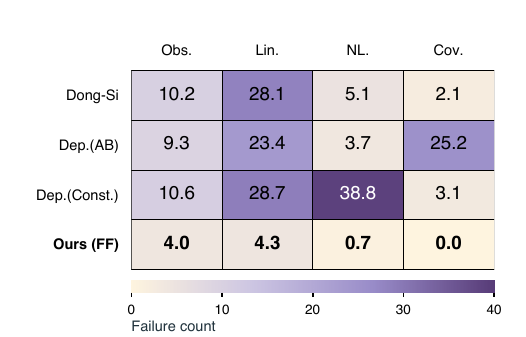}
\caption{Initialization failure counts by method and failure source on TUM-VI. Cell values and colors indicate the counts. Obs., Lin., NL., and Cov. denote insufficient observations, a rank-deficient linear system, divergent optimization, and covariance recovery failure, respectively.}
\label{fig:fail_count}
\end{figure}

Figure~\ref{fig:fail_count} shows that our initializer has fewer failed attempts due to insufficient observations or rank deficiency than any of the three feature-based baselines. The two depth-aided methods also fail at different later stages: covariance recovery accounts for the most failures of Dep.(AB), whereas nonlinear refinement accounts for the most failures of Dep.(Const.). Our initializer records fewer failures in each category. In particular, by using predicted geometry rather than tracked feature correspondences for its linear solution, it can still form constraints when few features can be tracked.

\begin{figure}[!htbp]
\centering
\includegraphics[width=1\columnwidth]{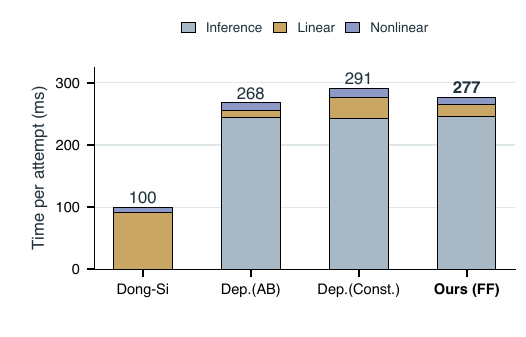}
\caption{Runtime per initialization attempt in milliseconds, separated into VGGT inference, linear solution, and nonlinear refinement. Numbers above the bars indicate total runtime.}
\label{fig:runtime}

\end{figure}

The sensory data span is distinct from the computation time for one attempt. Figure~\ref{fig:runtime} shows that VGGT inference accounts for most of the per-attempt runtime of the methods that use it. Our initializer takes about 0.28\,s per attempt, close to the two depth-aided methods. Dong-Si is a non-learning method and requires no network inference. A shorter attempt need not lead to earlier tracking: on TUM-VI, Dong-Si takes less time per attempt but uses a longer span of sensory data before it succeeds.

\subsection{Ablation Study}
We evaluate three design choices for our initializer. The default uses 100 points, RANSAC, and regional scales. We measure scale error both before and after nonlinear refinement.

The point count that gives the lowest scale error after refinement need not give the most reliable initialization. Sampling 500 points per image gives the lowest mean gravity direction error and the lowest scale error after refinement among the point counts tested. We choose 100 points per image because this setting initializes the largest fraction of windows. Increasing the count to 1000 requires more sensory data and reduces the success rate to 80.0\%.

RANSAC raises the success rate from 88.0\% to 94.7\% with 100 points per image. Regional scales also improve the success rate over one global scale, with little change in tracking error. Because LC does not converge with a 0.5\,s initialization window, we evaluate it with a 1\,s window. Its tracking errors are small on successful windows, but it initializes in only 40.0\% of windows even with the additional input.

\begin{table*}[!htbp]
\centering
\caption{Initialization ablations on TUM-VI: sampled-point count, RANSAC, and regional-scale parameterization. LC (1s) provides an additional comparison using a longer initialization window.}
\label{tab:tumvi_ablation}

\begingroup\small
\setlength{\tabcolsep}{2pt}
\renewcommand{\arraystretch}{1.1}
\begin{NiceTabularX}{\textwidth}{@{}l*{8}{>{\centering\arraybackslash}X}@{}}
\CodeBefore
  \rowcolor{blue!5}{5}
\Body
\toprule
& \makecell{Grav.\ Err.\\Lin. ($^\circ$) $\downarrow$} & \makecell{Vel.\ Err.\\Lin. (m/s) $\downarrow$} & \makecell{Scale Err.\\Lin.\ (\%) $\downarrow$} & \makecell{Scale Err.\\NL.\ (\%) $\downarrow$} & \makecell{Win.\ ATE\\($^\circ$/m) $\downarrow$} & \makecell{Traj.\ ATE\\($^\circ$/m) $\downarrow$} & \makecell{$T_{\mathrm{tot}}$\\(s) $\downarrow$} & \makecell{SR\\(\%) $\uparrow$} \\
\midrule
Pts.\ 10 & 2.83 & 0.35 & 38.03 & 29.62 & 3.05/0.075 & 1.83/0.058 & 1.10 & 86.7 \\
Pts.\ 20 & 3.08 & 0.40 & 41.83 & 30.08 & 3.35/0.077 & 1.96/0.063 & \textbf{1.03} & 89.3 \\
Pts.\ 50 & 3.19 & 0.39 & 43.48 & 28.63 & 3.46/0.071 & 2.15/0.070 & 1.08 & 89.3 \\
\textbf{Pts.\ 100 (Ours)} & 2.97 & 0.39 & 42.48 & 25.72 & 3.22/0.067 & 2.10/0.068 & 1.10 & \textbf{94.7} \\
Pts.\ 200 & 2.70 & 0.39 & 42.20 & 24.32 & 3.00/0.064 & 2.01/0.061 & 1.26 & 88.0 \\
Pts.\ 500 & 2.46 & 0.37 & 41.10 & \textbf{20.27} & 2.69/0.054 & 1.98/0.058 & 1.26 & 86.7 \\
Pts.\ 1000 & 2.47 & 0.40 & 43.50 & 21.38 & 2.67/0.055 & 2.38/0.068 & 1.48 & 80.0 \\
\midrule
w/o RANSAC & 2.99 & 0.39 & 42.13 & 25.12 & 3.22/0.065 & 2.14/0.071 & 1.05 & 88.0 \\
\midrule
Global Scale & 2.89 & 0.40 & 41.13 & 24.87 & 3.17/0.066 & 2.22/0.067 & 1.10 & 89.3 \\
\midrule
LC (1s) & \textbf{1.25} & \textbf{0.21} & \textbf{13.73} & - & \textbf{0.81}/\textbf{0.028} & \textbf{1.46}/\textbf{0.027} & 4.71 & 40.0 \\
\bottomrule
\end{NiceTabularX}
\endgroup
\end{table*}

To test whether the initializer depends on a particular geometry model, we replace VGGT~\citep{Wang2025VGGTVisuala} with Depth Anything 3 (DAv3)~\citep{Lin2025DepthAnything} or $\pi^3$~\citep{Wang2026Pi3}, using the $\pi^3X$ variant for the latter. Only the source of predicted geometry changes.

Table~\ref{tab:model_ablation_linear} shows that both alternatives reduce mean gravity direction and initial velocity errors relative to VGGT across the six room sequences. The $\pi^3X$ variant yields the lowest mean errors in both gravity direction and initial velocity. By conditioning its geometry predictions on calibrated camera intrinsics, $\pi^3X$ reduces the reprojection error introduced by inaccurate intrinsics predictions. Thus the same linear formulation can use predictions from different models, and the choice of model affects the accuracy of the recovered initial state.

\begin{table*}[!htbp]
\centering
\caption{Effect of the feed-forward backbone on linear initialization on TUM-VI: gravity direction error ($^\circ$) / initial velocity error (m/s) ($\downarrow$).}

\label{tab:model_ablation_linear}
\begingroup\small
\setlength{\tabcolsep}{2pt}
\renewcommand{\arraystretch}{1.1}
\begin{NiceTabularX}{\textwidth}{@{}l*{7}{>{\centering\arraybackslash}X}@{}}
\CodeBefore
  \rowcolor{blue!5}{2}
\Body
\toprule
Model & room1 & room2 & room3 & room4 & room5 & room6 & Average \\
\midrule
Ours~(VGGT) & 3.57 / 0.33 & 3.22 / 0.48 & 2.86 / 0.55 & 2.45 / 0.31 & 3.77 / 0.28 & 1.95 / 0.41 & 2.97 / 0.39 \\
Ours~(DAv3) & 1.84 / 0.21 & 2.32 / 0.59 & 2.21 / 0.55 & 2.29 / 0.31 & 1.53 / 0.15 & 1.36 / 0.27 & 1.92 / 0.35 \\
Ours~($\pi^3$) & 2.08 / 0.25 & 1.57 / 0.34 & 2.20 / 0.43 & 1.41 / 0.15 & 2.54 / 0.22 & 1.02 / 0.24 & \textbf{1.80 / 0.27} \\
\bottomrule
\end{NiceTabularX}
\endgroup
\end{table*}

\subsection{Evaluation on Self-Collected Dataset}
To validate the generalization and applicability of the feature-free formulation, we evaluate a self-collected dataset spanning structured indoor, visually degraded indoor, and outdoor scenes. A RealSense D455 records RGB images at 30\,Hz and consumer-grade IMU measurements at 200\,Hz. Each recording lasts approximately 25\,s and includes figure-eight motion designed for initialization validation.

These recordings have no ground truth, so we use a qualitative criterion: initialization must lead to tracking without obvious drift. All methods use a 2\,s initialization window. Table~\ref{tab:self_collected} reports the outcome for each recording.

\begin{table}[t]
\centering
\caption{Initialization outcomes and overall success rates on the self-collected dataset.}

\label{tab:self_collected}
\begingroup\scriptsize
\setlength{\tabcolsep}{2pt}
\renewcommand{\arraystretch}{1.1}
\begin{NiceTabular*}{\columnwidth}{@{}l@{\extracolsep{\fill}}ccccccc@{}}[create-medium-nodes]
\CodeBefore[create-cell-nodes]
  \begin{tikzpicture}
    \fill[black!7] (2-|1) rectangle (3-|last)
                   (5-|1) rectangle (6-|last)
                   (10-|1) rectangle (11-|last);
  \end{tikzpicture}
  \MethodColumnShade{1}{2}
\Body
\toprule
Seq. & \makecell{Ours\\(FF)} & \makecell{Dep.\\(Const.)} & \makecell{Dep.\\(AB)} & \makecell{Dong-\\Si} & LC & sqrtVINS & DRT \\
\midrule
\multicolumn{8}{l}{\textit{Indoor-Structured}} \\
office\_01 & \cmark & \cmark & \cmark & \cmark & \cmark & \cmark & \cmark \\
office\_02 & \cmark & \cmark & \cmark & \cmark & \cmark & \cmark & \cmark \\
\midrule
\multicolumn{8}{l}{\textit{Indoor-Degraded}} \\
printer\_01 & \cmark & \xmark & \cmark & \xmark & \xmark & \xmark & \xmark \\
printer\_02 & \cmark & \xmark & \xmark & \xmark & \xmark & \xmark & \xmark \\
lift\_01 & \cmark & \xmark & \xmark & \xmark & \xmark & \cmark & \cmark \\
lift\_02 & \cmark & \xmark & \xmark & \xmark & \xmark & \xmark & \xmark\\
\midrule
\multicolumn{8}{l}{\textit{Outdoor}} \\
outdoor\_01 & \cmark & \xmark & \xmark & \cmark & \xmark & \cmark & \xmark\\
outdoor\_02 & \cmark & \cmark & \xmark & \xmark & \xmark & \xmark & \xmark\\
outdoor\_03 & \cmark & \cmark & \cmark & \xmark & \cmark & \cmark & \cmark\\
outdoor\_04 & \xmark & \xmark & \xmark & \xmark & \xmark & \xmark & \xmark\\
\midrule
$SR$ (\%) $\uparrow$ & \textbf{90} & 40 & 40 & 30 & 30 & 50 & 40 \\
\bottomrule
\end{NiceTabular*}
\endgroup
\par\vspace{3pt}\parbox{\columnwidth}{\scriptsize \cmark: successful initialization without obvious drift. \xmark: failure or severe drift.}

\end{table}

\begin{figure}[!htbp]
\centering
\includegraphics[width=1\columnwidth]{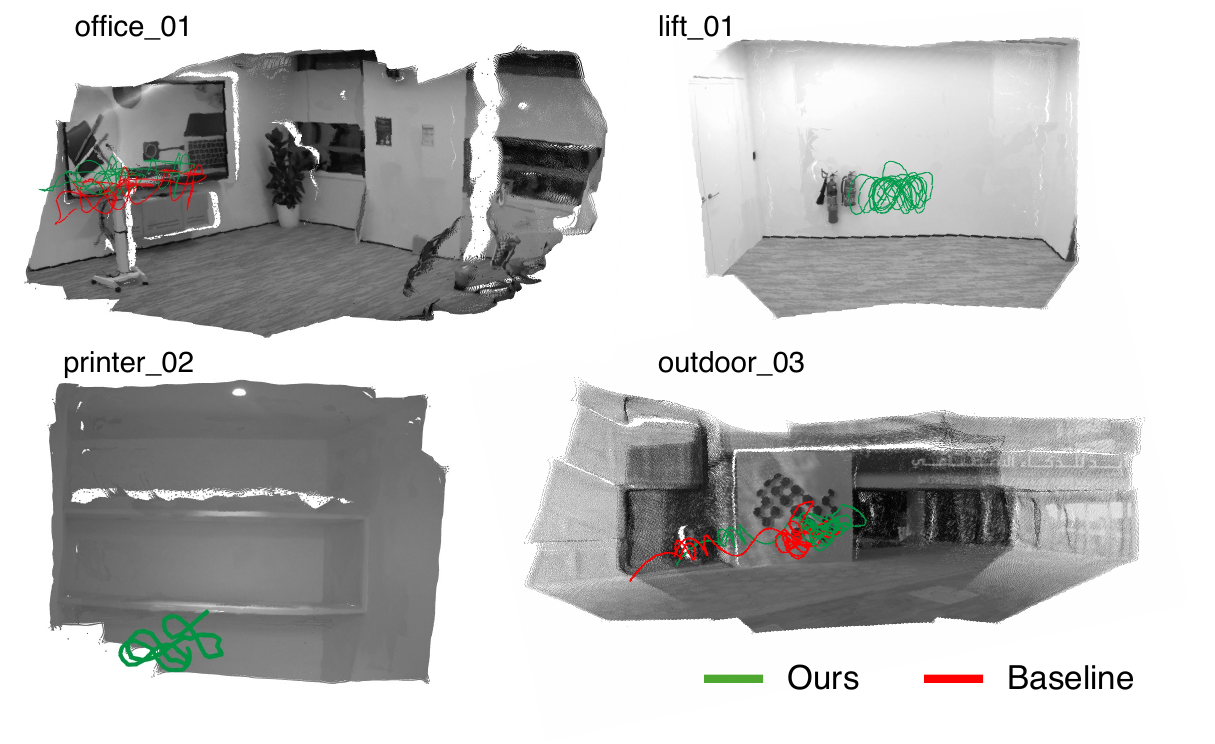}
\caption{Qualitative trajectories from the self-collected dataset. Green denotes Ours~(FF) ~\citep{Zhang2026FeatureFreeInitialization}, and red denotes the baseline shown for comparison.}
\label{fig:qualitative}

\end{figure}
All methods initialize successfully in the two structured indoor recordings. The clearest difference appears in the degraded indoor scenes, where only 50--60 features are detected per frame on average. Our initializer succeeds in all four recordings, while no baseline succeeds in more than one. Figure~\ref{fig:qualitative} shows representative trajectories from the self-collected dataset. Outdoors, our initializer succeeds in three of the four recordings. None of the methods succeeds on the open-sky sequence outdoor\_04, where the images offer few geometric cues.

\section{Experimental Evaluation of Pose Tracking and Reconstruction}
\label{sec:vistream_evaluation}
To comprehensively evaluate VIStream's odometry accuracy and robustness, metric 3D reconstruction quality, and runtime performance, we compare it with a broad range of baselines across multiple datasets spanning diverse environments.

\subsection{Experimental Setup}
\label{sec:datasets_protocols}
\paragraph{Datasets.}
Table~\ref{tab:datasets} summarizes the three evaluation datasets. Oxford Spires~\citep{Tao2025OxfordSpires} covers walking routes through Oxford and provides ground-truth trajectories and terrestrial laser scans of the sites. KITTI-360~\citep{Liao2023KITTI360} covers urban driving routes and provides ground-truth vehicle poses along each drive. UMA-VI~\citep{ZunigaNoel2020UMAVI} covers indoor and outdoor routes under varied visual conditions and provides ground-truth poses only for the start and end segments.

\begin{table*}[t]
    \centering
    \caption{Evaluation datasets, ground truth, and metrics.}
    \label{tab:datasets}
    \small
    \begin{tabularx}{\textwidth}{@{}l@{\hspace{1.6em}}l@{\hspace{1.6em}}l@{\hspace{1.6em}}>{\raggedright\arraybackslash}X@{}}
        \toprule
        Dataset & Sequences & Ground truth & Metrics \\
        \midrule
        Oxford Spires & 12 sessions & Trajectory and TLS map &
            Position and attitude ATE RMSE (m, $^\circ$) \\
        & & & Accuracy and completeness (m); F1 at 10\,cm, 20\,cm, and 1\,m \\
        \addlinespace[2pt]
        KITTI-360 & 8 drives & Trajectory &
            Relative translation error (\%) and rotation error ($^\circ$/100\,m) \\
        \addlinespace[2pt]
        UMA-VI & 30 sessions & Start/end segments &
            Endpoint translation drift (m) and rotation drift ($^\circ$) \\
        \bottomrule
    \end{tabularx}
\end{table*}

\paragraph{Evaluation Protocols.}
By default, we run each method three times per sequence and select the run with the median position error. We use SE(3) alignment for metric trajectories estimated from RGB and IMU data and $\mathrm{Sim}(3)$ alignment for trajectories estimated from images alone. On Oxford Spires, we report position and attitude ATE as root mean square errors in metres and degrees, respectively. On KITTI-360, we report relative translation and rotation errors following the KITTI odometry benchmark~\citep{Geiger2012KITTI}. On UMA-VI, we align the estimated trajectory independently to the start and end ground-truth positions and use the difference between these alignments to measure accumulated translation and rotation drift~\citep{ZunigaNoel2020UMAVI}. For trajectories requiring scale alignment, we fit a single scale at the start and use it at both endpoints.

Following ORB-SLAM3~\citep{Campos2021ORBSLAM3}, we report the number of successful sequences and the mean translation and rotation errors over those sequences. A sequence fails if it yields no evaluable trajectory or exceeds the translation error limit for its dataset. On Oxford Spires, the position ATE limit is the larger of 10\,m and 10\% of the ground-truth path length. On KITTI-360, the relative translation error limit is 10\%~\citep{Geiger2012KITTI}. On UMA-VI, the endpoint translation drift limit is 10\,m.

\paragraph{Baselines.}
To fully evaluate VIStream's odometry and reconstruction performance, we compare it with both visual-inertial methods and reconstruction methods.
\begin{enumerate}[label=(\arabic*)]
\item \textbf{Visual-inertial methods}: OpenVINS~\citep{Geneva2020OpenVINSResearch}, sqrtVINS~\citep{Peng2025sqrtmathbfVINS}, VINS-Mono~\citep{Qin2018VINSMonoRobust}, and ORB-SLAM3~\citep{Campos2021ORBSLAM3}.
\item \textbf{Reconstruction methods.} The chunk-based methods include VGGT-SLAM~\citep{Maggio2025VGGTSLAM}, VGGT-SLAM 2.0~\citep{Maggio2026VGGTSLAM2}, VGGT-Long~\citep{Deng2025VGGTLong}, and LoGeR~\citep{Zhang2026LoGeR}. The streaming reconstruction methods include CUT3R~\citep{Wang2025Continuous3D}, TTT3R~\citep{Chen2026TTT3R3D}, LingBot-Map~\citep{Chen2026LingBotMap}, HorizonStream~\citep{Cheng2026HorizonStream}, SURE-Map~\citep{Liu2026SUREMap}, and SLAM-Former~\citep{Yuan2025SLAMFormer}. MASt3R-SLAM~\citep{Murai2025MASt3RSLAMRealTime} uses pairwise pointmaps for tracking and mapping. ScaRF-SLAM~\citep{zhang2026scarfslam} uses poses from monocular-inertial ORB-SLAM3 for reconstruction. In the tables, +LC denotes loop closure.
\end{enumerate}
\subsection{Streaming Odometry Evaluation}
\label{sec:streaming_odometry_evaluation}
The main odometry tables compare VIStream with four visual-inertial baselines and five reconstruction methods (MASt3R-SLAM, VGGT-SLAM 2.0, VGGT-Long, LingBot-Map, and HorizonStream). The supplementary material reports per-sequence results and comparisons with additional methods.

\begin{figure*}[t]
\centering
\includegraphics{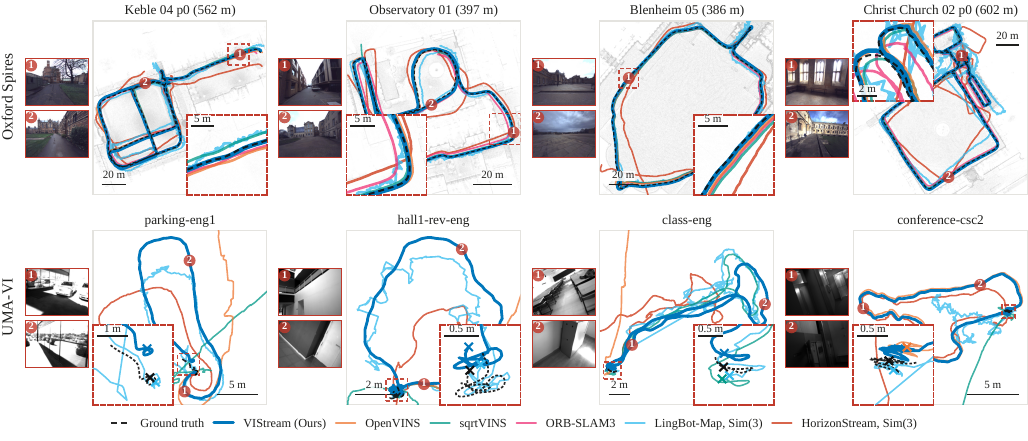}
\caption{Representative top-view trajectories on Oxford Spires (top) and UMA-VI (bottom), aligned as in Tables~\ref{tab:oxford_trajectories} and~\ref{tab:uma_endpoints}. UMA-VI ground truth is available only for the start and end segments. Enlarged views show the dashed regions, with crosses marking the final estimated and ground-truth positions on UMA-VI. Numbered images show camera frames at the marked positions.}
\label{fig:oxford_trajectories}
\end{figure*}

On Oxford Spires, VIStream achieves the lowest mean position ATE and attitude ATE of all methods in Table~\ref{tab:oxford_trajectories}, at 0.75\,m and $0.6^\circ$, respectively. Across the five sites, VIStream ranks first in position accuracy at four and first or joint first in attitude accuracy at four. Compared with standalone HorizonStream, which supplies VIStream's geometry predictions, VIStream reduces mean position ATE from 9.68\,m to 0.75\,m and mean attitude ATE from $15.6^\circ$ to $0.6^\circ$. Figure~\ref{fig:oxford_trajectories} compares representative estimated paths with ground truth.

\begin{table*}[t]
\centering
\caption{Odometry evaluation on Oxford Spires. Mean position [m] / attitude [$^\circ$] ATE RMSE ($\downarrow$) per site.}
\label{tab:oxford_trajectories}
\begingroup\scriptsize
\setlength{\tabcolsep}{1.8pt}
\renewcommand{\arraystretch}{1.1}
\begin{NiceTabular*}{\textwidth}{@{}l@{\extracolsep{\fill}}cccccccccc@{}}[create-medium-nodes]
\CodeBefore[create-cell-nodes]
  \MethodColumnShade{2}{6}
\Body
\toprule
 & \multicolumn{5}{c}{Visual-inertial methods} & \multicolumn{5}{c}{Reconstruction methods} \\
\cmidrule(lr){2-6}\cmidrule(l){7-11}
Site & \makecell{OpenVINS} & \makecell{sqrtVINS} & \makecell{VINS-Mono} & \makecell{ORB-SLAM3} & \makecell{\textbf{VIStream}\\\textbf{(Ours)}} & \makecell{MASt3R-SLAM\\(+LC)} & \makecell{VGGT-SLAM 2.0\\(+LC)} & \makecell{VGGT-Long\\(+LC)} & \makecell{LingBot-Map} & \makecell{HorizonStream} \\
\midrule
Keble (4) & 2.70/1.4 & 1.07/1.4 & 4.40/1.2 & 1.02/\textbf{0.6} & \textbf{0.80}/0.7 & 14.40/11.8$^{3/4}$ & 5.78/30.0$^{3/4}$ & 14.33/39.2 & 3.50/10.2 & 9.90/17.3 \\
Observatory (2) & 0.49/0.5 & 1.04/1.1 & 1.60/\textbf{0.4} & 3.76/2.1 & \textbf{0.44}/\textbf{0.4} & 14.62/14.7 & 3.24/6.1 & 2.44/5.1 & 2.66/4.8 & 6.01/13.8 \\
Blenheim (3) & 1.22/1.1 & 0.87/0.8 & 4.06/0.8 & 1.98/0.8 & \textbf{0.82}/\textbf{0.7} & $\times$$^{0/3}$ & 3.74/4.4 & 4.67/6.2 & 5.15/5.1 & 13.42/12.6 \\
Christ Church (2) & 0.51/0.9 & 0.45/0.9 & 1.34/1.3 & 0.99/\textbf{0.8} & \textbf{0.44}/\textbf{0.8} & 20.29/8.5$^{1/2}$ & 1.99/5.1 & 7.37/13.5 & 6.70/25.7 & 9.89/23.1 \\
Bodleian (1) & 2.80/0.5 & \textbf{0.43}/0.6 & 6.74/0.6 & 9.20/0.8 & 1.57/\textbf{0.4} & 44.31/28.7 & 8.27/5.0 & 13.76/7.0 & 6.48/6.5 & 4.44/6.2 \\
\midrule
Mean & 1.60/1.0 & 0.86/1.1 & 3.54/1.0 & 2.39/0.9 & \textbf{0.75}/\textbf{0.6} & 19.58/14.6 & 4.30/11.9 & 8.73/18.3 & 4.55/10.3 & 9.68/15.6 \\
\#Succ & \textbf{12/12} & \textbf{12/12} & \textbf{12/12} & \textbf{12/12} & \textbf{12/12} & 7/12 & 11/12 & \textbf{12/12} & \textbf{12/12} & \textbf{12/12} \\
\bottomrule
\end{NiceTabular*}
\endgroup
\par\vspace{3pt}\parbox{\textwidth}{\scriptsize Means exclude failed sequences. $\times$ denotes failure, and $k/n$ gives the number of successful sequences. Bold indicates the best results.}
\end{table*}

KITTI-360 tests metric odometry over long driving routes with weak inertial excitation during nearly constant-velocity motion. Across drives of 1.4 to 11.6\,km, VIStream achieves the lowest mean relative translation and rotation errors in Table~\ref{tab:kitti360_trajectories}, at 1.23\% and $0.20^\circ$/100\,m. Its mean translation error is 32\% lower than that of sqrtVINS, with both methods completing all eight drives. The scale of a $\mathrm{Sim}(3)$ alignment of VIStream's trajectories deviates from one by only 0.8\% on average, compared with 1.6 to 1.9\% for OpenVINS, sqrtVINS, and ORB-SLAM3. The low relative drift and small scale correction indicate that VIStream maintains near-metric scale on these driving sequences. All five reconstruction baselines exceed the 10\% translation error threshold on almost every drive with an evaluable trajectory, even after $\mathrm{Sim}(3)$ alignment.

\begin{table*}[t]
\centering
\caption{Odometry evaluation on KITTI-360. Mean relative translation [\%] / rotation [$^\circ$/100\,m] error ($\downarrow$) per drive.}
\label{tab:kitti360_trajectories}
\begingroup\scriptsize
\setlength{\tabcolsep}{1.8pt}
\renewcommand{\arraystretch}{1.1}
\begin{NiceTabular*}{\textwidth}{@{}l@{\extracolsep{\fill}}cccccccccc@{}}[create-medium-nodes]
\CodeBefore[create-cell-nodes]
  \MethodColumnShade{2}{6}
\Body
\toprule
 & \multicolumn{5}{c}{Visual-inertial methods} & \multicolumn{5}{c}{Reconstruction methods} \\
\cmidrule(lr){2-6}\cmidrule(l){7-11}
Drive & \makecell{OpenVINS} & \makecell{sqrtVINS} & \makecell{VINS-Mono} & \makecell{ORB-SLAM3} & \makecell{\textbf{VIStream}\\\textbf{(Ours)}} & \makecell{MASt3R-SLAM\\(+LC)} & \makecell{VGGT-SLAM 2.0\\(+LC)} & \makecell{VGGT-Long\\(+LC)} & \makecell{LingBot-Map} & \makecell{HorizonStream} \\
\midrule
0000 & 1.37/0.18 & 1.58/0.19 & \textcolor{black!45}{259.18/13.23} & 1.03/\textbf{0.13} & \textbf{1.02}/0.16 & \textcolor{black!45}{10.45/2.10} & \textcolor{black!45}{20.11/3.48} & \textcolor{black!45}{48.51/2.11} & \textcolor{black!45}{22.54/2.24} & \textcolor{black!45}{11.06/2.73} \\
0002 & \textcolor{black!45}{56849.75/1.80} & 1.48/0.27 & \textcolor{black!45}{141.25/20.70} & \textbf{0.93}/\textbf{0.18} & 1.11/0.20 & \textcolor{black!45}{39.78/2.77} & \textcolor{black!45}{35.78/7.77} & \textcolor{black!45}{44.02/4.29} & \textcolor{black!45}{28.34/3.07} & \textcolor{black!45}{25.19/6.59} \\
0003 & \textcolor{black!45}{791.86/0.77} & 1.91/0.27 & \textcolor{black!45}{98.73/32.07} & 4.28/\textbf{0.17} & \textbf{1.29}/\textbf{0.17} & \textcolor{black!45}{35.00/3.53} & \textcolor{black!45}{24.66/2.07} & \textcolor{black!45}{16.63/1.93} & 7.99/1.41 & \textcolor{black!45}{10.59/2.92} \\
0004 & 2.07/0.27 & 1.77/0.28 & \textcolor{black!45}{117.49/19.23} & 4.28/0.46 & \textbf{1.19}/\textbf{0.20} & \textcolor{black!45}{20.31/2.05} & \textcolor{black!45}{25.15/5.24} & \textcolor{black!45}{60.54/5.46} & \textcolor{black!45}{32.77/2.62} & \textcolor{black!45}{12.70/4.40} \\
0005 & \textbf{0.95}/\textbf{0.24} & 1.13/0.25 & \textcolor{black!45}{99.07/26.60} & 1.56/0.28 & 1.01/\textbf{0.24} & \textcolor{black!45}{16.65/1.43} & \textcolor{black!45}{53.19/4.13} & \textcolor{black!45}{53.30/6.94} & \textcolor{black!45}{14.94/2.56} & \textcolor{black!45}{12.81/4.94} \\
0006 & \textbf{0.99}/0.18 & 1.12/0.20 & \textcolor{black!45}{141.25/20.42} & 1.00/\textbf{0.16} & 1.06/0.18 & $\times$ & \textcolor{black!45}{53.64/5.41} & \textcolor{black!45}{47.53/3.07} & \textcolor{black!45}{26.94/2.85} & \textcolor{black!45}{29.85/5.25} \\
0009 & 2.33/0.27 & 1.31/0.25 & \textcolor{black!45}{184.42/18.31} & 1.30/\textbf{0.14} & \textbf{1.10}/0.19 & \textcolor{black!45}{10.69/7.74} & \textcolor{black!45}{22.62/2.51} & \textcolor{black!45}{53.67/3.53} & \textcolor{black!45}{24.85/2.85} & \textcolor{black!45}{20.34/3.85} \\
0010 & \textcolor{black!45}{12474.26/17.39} & 4.24/\textbf{0.23} & \textcolor{black!45}{101.39/16.95} & \textbf{1.31}/0.24 & 2.09/\textbf{0.23} & \textcolor{black!45}{10.06/4.19} & \textcolor{black!45}{40.31/2.75} & \textcolor{black!45}{57.62/1.39} & \textcolor{black!45}{14.89/1.82} & \textcolor{black!45}{12.67/2.35} \\
\midrule
Mean & 1.54/0.23 & 1.82/0.24 & $\times$ & 1.96/0.22 & \textbf{1.23}/\textbf{0.20} & $\times$ & $\times$ & $\times$ & 7.99/1.41 & $\times$ \\
\#Succ & 5/8 & \textbf{8/8} & 0/8 & \textbf{8/8} & \textbf{8/8} & 0/8 & 0/8 & 0/8 & 1/8 & 0/8 \\
\bottomrule
\end{NiceTabular*}
\endgroup
\par\vspace{3pt}\parbox{\textwidth}{\scriptsize Means exclude failed drives. $\times$ denotes failure, and grey values exceed the 10\% translation error threshold. Bold indicates the best results.}
\end{table*}

\begin{figure*}[t]
\centering
\includegraphics{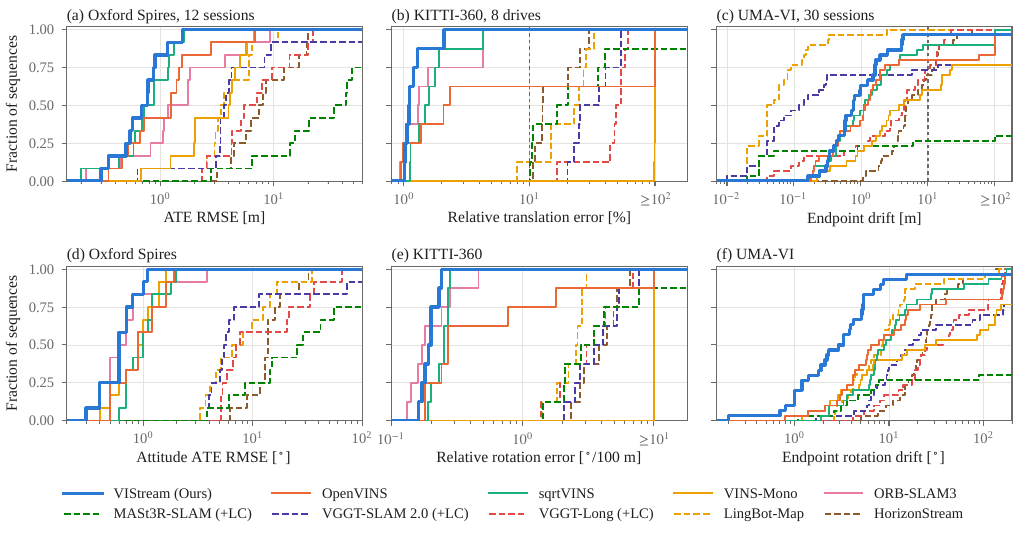}
\caption{Cumulative distributions of position errors (top) and attitude errors (bottom) on Oxford Spires, KITTI-360, and UMA-VI, measured as ATE RMSE, KITTI relative error, and endpoint drift, respectively. Each curve shows the proportion of sequences with errors below the threshold on the horizontal axis. }
\label{fig:cumulative_error}
\end{figure*}

UMA-VI tests tracking robustness under challenging visual conditions, including low texture, sun overexposure, and illumination changes. VIStream succeeds on 29 of 30 sessions, the highest success count among the visual-inertial methods in Table~\ref{tab:uma_endpoints}, including all sessions in the low-texture, sun-overexposure, and illumination-change groups. The advantage is particularly clear under sun overexposure and low texture, where VIStream succeeds on all nine sessions, compared with seven for sqrtVINS and five for OpenVINS. Across the evaluated sessions, VIStream maintains a mean endpoint translation drift of 1.20\,m and achieves the lowest mean rotation drift of all methods, at $3.6^\circ$. ORB-SLAM3 repeatedly loses tracking under low texture or illumination changes and produces no evaluable trajectory, consistent with difficulties previously reported for ORB-SLAM2 on UMA-VI~\mbox{\citep{ZunigaNoel2020UMAVI,Xu2023AirVOIlluminationRobust}}. LingBot-Map's attention to historical tokens helps align revisited views~\citep{Chen2026LingBotMap}, contributing to its low endpoint translation drift. However, Fig.~\ref{fig:oxford_trajectories} shows pronounced trajectory jitter that this endpoint metric fails to capture. Figure~\ref{fig:cumulative_error} further summarizes the error distributions across all sessions, including those above the failure thresholds.

\begin{table*}[t]
\centering
\caption{Odometry evaluation on UMA-VI. Mean endpoint translation [m] / rotation [$^\circ$] drift ($\downarrow$) per scenario.}
\label{tab:uma_endpoints}
\begingroup\scriptsize
\setlength{\tabcolsep}{1.8pt}
\renewcommand{\arraystretch}{1.1}
\begin{NiceTabular*}{\textwidth}{@{}l@{\extracolsep{\fill}}cccccccccc@{}}[create-medium-nodes]
\CodeBefore[create-cell-nodes]
  \MethodColumnShade{2}{6}
\Body
\toprule
 & \multicolumn{5}{c}{Visual-inertial methods} & \multicolumn{5}{c}{Reconstruction methods} \\
\cmidrule(lr){2-6}\cmidrule(l){7-11}
Scenario & \makecell{OpenVINS} & \makecell{sqrtVINS} & \makecell{VINS-Mono} & \makecell{ORB-SLAM3} & \makecell{\textbf{VIStream}\\\textbf{(Ours)}} & \makecell{MASt3R-SLAM\\(+LC)} & \makecell{VGGT-SLAM 2.0\\(+LC)} & \makecell{VGGT-Long\\(+LC)} & \makecell{LingBot-Map} & \makecell{HorizonStream} \\
\midrule
Indoor (5) & 2.12/15.5$^{3/5}$ & 2.82/16.3 & 8.18/154$^{1/5}$ & $\times$$^{0/5}$ & 1.02/\textbf{3.7} & 0.32/32.0$^{3/5}$ & 0.14/32.8$^{4/5}$ & 5.13/41.5$^{4/5}$ & \textbf{0.11}/14.6 & 4.22/39.6$^{3/5}$ \\
Indoor--outdoor (5) & 1.58/7.8 & 2.72/10.2 & 1.72/10.5 & $\times$$^{0/5}$ & 1.62/\textbf{2.6}$^{4/5}$ & $\times$$^{0/5}$ & \textbf{0.07}/10.3$^{3/5}$ & 6.13/158$^{3/5}$ & 0.11/36.0 & 5.38/19.6$^{3/5}$ \\
Outdoor (6) & 0.96/11.6 & 1.75/19.7 & 3.38/4.0$^{5/6}$ & $\times$$^{0/6}$ & 1.76/\textbf{3.3} & $\times$$^{0/6}$ & \textbf{0.05}/11.0$^{4/6}$ & 1.61/12.9$^{3/6}$ & 0.44/24.4 & 4.98/48.1$^{4/6}$ \\
Sun overexposure (4) & 1.37/4.8$^{1/4}$ & 1.26/5.8$^{2/4}$ & 1.99/9.3$^{2/4}$ & $\times$$^{0/4}$ & 1.98/3.8 & \textbf{0.03}/\textbf{3.1}$^{1/4}$ & 0.14/11.2$^{3/4}$ & 2.90/93.4 & 0.04/4.4 & 7.55/32.9$^{2/4}$ \\
Low texture (5) & 0.64/6.0$^{4/5}$ & 0.66/7.3 & 1.10/31.6$^{1/5}$ & $\times$$^{0/5}$ & 0.50/6.8 & 3.02/\textbf{5.9}$^{2/5}$ & 0.14/28.0 & 0.70/13.8$^{4/5}$ & \textbf{0.11}/12.0 & 4.32/17.0 \\
Illumination change (5) & 0.29/4.6 & 0.39/4.5$^{4/5}$ & 1.03/25.5$^{4/5}$ & $\times$$^{0/5}$ & 0.44/\textbf{1.6} & \textbf{0.03}/3.8$^{2/5}$ & 1.94/59.5$^{3/5}$ & 3.02/30.5$^{4/5}$ & 0.04/5.5 & 1.58/11.0$^{4/5}$ \\
\midrule
Mean & 1.06/8.6 & 1.69/11.7 & 2.38/21.0 & $\times$ & 1.20/\textbf{3.6} & 0.89/14.8 & 0.36/25.4 & 3.19/55.9 & \textbf{0.15}/16.8 & 4.37/26.9 \\
\#Succ & 24/30 & 27/30 & 18/30 & 0/30 & 29/30 & 8/30 & 22/30 & 22/30 & \textbf{30/30} & 21/30 \\
\bottomrule
\end{NiceTabular*}
\endgroup
\par\vspace{3pt}\parbox{\textwidth}{\scriptsize Means exclude failed sequences. $\times$ denotes failure, and $k/n$ gives the number of successful sequences. Bold indicates the best results.}
\end{table*}

\subsection{Metric 3D Reconstruction Evaluation}
\label{sec:metric_reconstruction_evaluation}
We evaluate VIStream and ten reconstruction baselines on Oxford Spires. We apply the trajectory alignment to each reconstructed map without additional map registration, so the evaluation captures both pose and geometry errors. We report accuracy, completeness, and F1 at distance thresholds of 10\,cm, 20\,cm, and 1\,m, following the Oxford Spires evaluation protocol~\citep{Tao2025OxfordSpires}. The supplementary material details map processing and evaluation.

\begin{table}[t]
\centering
\caption{Reconstruction evaluation on Oxford Spires. Results are averaged over sessions with an evaluable map for each method.}
\label{tab:oxford_reconstruction}
\begingroup\scriptsize
\setlength{\tabcolsep}{2pt}
\begin{NiceTabular*}{\columnwidth}{@{}l@{\extracolsep{\fill}}ccccc@{}}
\CodeBefore
  \rowcolor{blue!5}{2}
\Body
\toprule
Method & \makecell{Acc. $\downarrow$\\{[}m{]}} & \makecell{Comp. $\downarrow$\\{[}m{]}} & \makecell{F1 $\uparrow$\\10\,cm} & \makecell{F1 $\uparrow$\\20\,cm} & \makecell{F1 $\uparrow$\\1\,m} \\
\midrule
\textbf{VIStream (Ours)} & \textbf{0.27} & \textbf{0.77} & \textbf{0.45} & \textbf{0.63} & \textbf{0.89} \\
ScaRF-SLAM & 0.43 & 3.59 & 0.16 & 0.24 & 0.50 \\
MASt3R-SLAM (+LC) & 1.35$^{9/12}$ & 16.03 & 0.08 & 0.13 & 0.30 \\
VGGT-SLAM 2.0 (+LC) & 1.20$^{11/12}$ & 1.67 & 0.16 & 0.26 & 0.59 \\
VGGT-Long (+LC) & 2.05 & 2.40 & 0.09 & 0.17 & 0.50 \\
LingBot-Map & 0.61 & 2.96 & 0.15 & 0.23 & 0.54 \\
HorizonStream & 1.14 & 1.61 & 0.14 & 0.24 & 0.62 \\
CUT3R & 3.24 & 10.23 & 0.05 & 0.08 & 0.24 \\
TTT3R & 2.93 & 13.49 & 0.03 & 0.06 & 0.16 \\
LoGeR & 1.98 & 1.06 & 0.12 & 0.22 & 0.60 \\
VGGT-SLAM (+LC) & 1.87$^{8/12}$ & 4.78 & 0.06 & 0.10 & 0.32 \\
\bottomrule
\end{NiceTabular*}
\endgroup
\par\vspace{3pt}\parbox{\columnwidth}{\scriptsize Bold indicates the best results. Superscripts $k/12$ give the number of sessions with an evaluable map when fewer than 12 are available.}
\end{table}

\begin{figure*}[t]
\centering
\includegraphics[width=\textwidth]{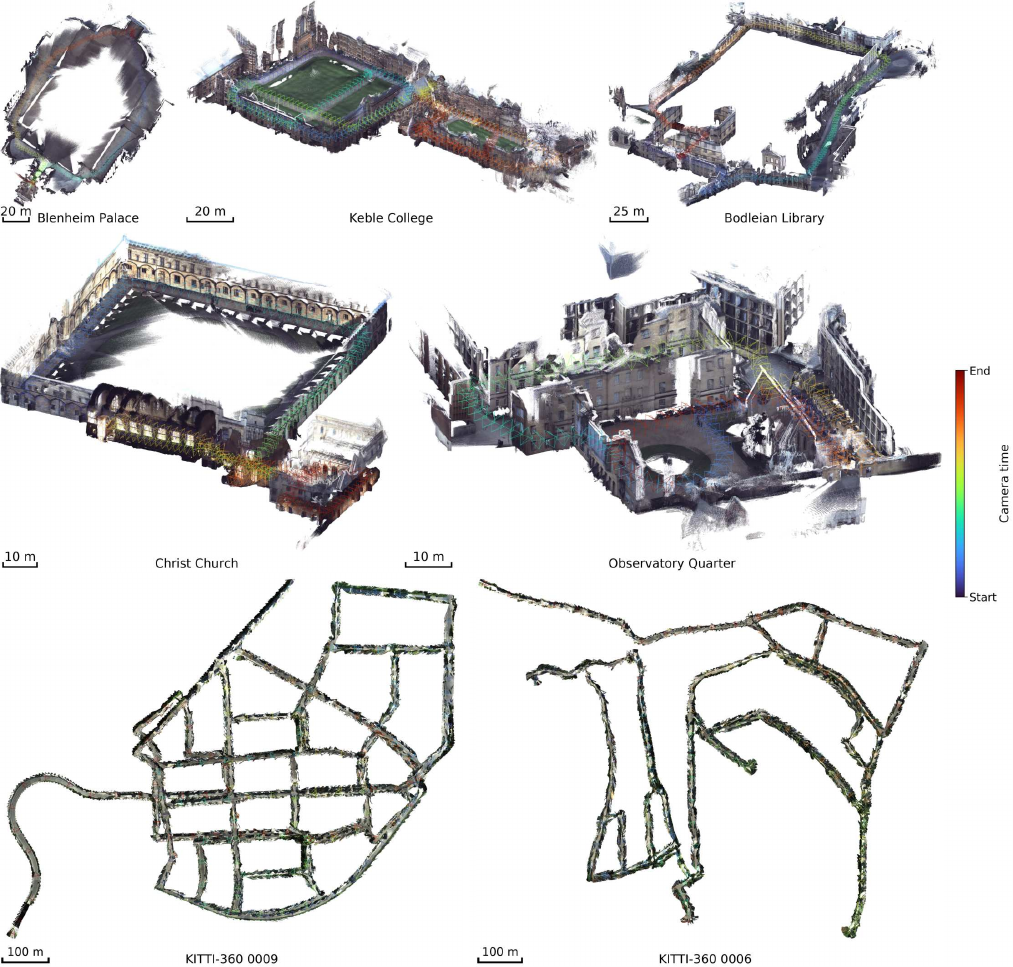}
\caption{Dense reconstructions produced by VIStream on five Oxford Spires sites and two KITTI-360 drives. Camera frusta show the estimated poses and are colored by acquisition time, normalized separately within each scene.}
\label{fig:oxford_reconstruction_overview}
\end{figure*}

\begin{figure*}[t]
\centering
\includegraphics{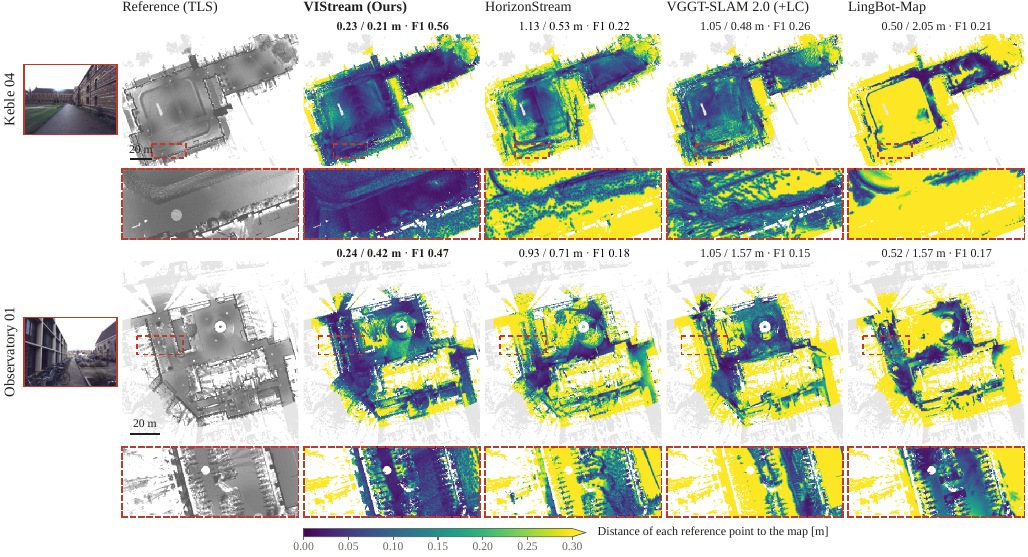}
\caption{Completeness errors. Reconstruction evaluation uses ground-truth points within 15\,m horizontally of the ground-truth trajectory. These points are colored by distance to the reconstructed map. Points outside this region appear in light grey. Enlarged views show the dashed regions at full point density. Annotations give accuracy / completeness in metres and F1 at 10\,cm.}
\label{fig:oxford_reconstruction}
\end{figure*}

Figure~\ref{fig:oxford_reconstruction_overview} shows detailed building facades on Oxford Spires and large-scale reconstructions along KITTI-360 driving routes. VIStream achieves the lowest mean accuracy and completeness errors and the highest mean F1 at all three thresholds in Table~\ref{tab:oxford_reconstruction}. At 10\,cm, VIStream achieves a mean F1 of 0.45, compared with 0.16 for ScaRF-SLAM and 0.14 for standalone HorizonStream. ScaRF-SLAM's aggressive point-cloud filtering retains accurate points but limits surface coverage, yielding accuracy and completeness errors of 0.43\,m and 3.59\,m, respectively. The gain over HorizonStream under the same model inference settings demonstrates the benefit of visual-inertial fusion for reconstruction. More accurate poses and consistent metric scales help align depth predictions across views, improving surface agreement and coverage. In Fig.~\ref{fig:oxford_reconstruction}, VIStream produces broader regions of low surface distance at both Keble and Observatory, with the enlarged views showing closer agreement along courtyard boundaries and building facades.

\subsection{Ablation Studies}
\label{sec:streaming_ablation_runtime}
We use the ablations in Table~\ref{tab:ablation} to distinguish the contribution of individual model-derived factors from that of the shared alignment and to test how the choice of geometry model affects the estimator.

\noindent\begin{minipage}{\columnwidth}
We compare the following variants with full VIStream:
\begin{itemize}
\item \textbf{w/o model-derived factors} removes all three model-derived residuals in Eqs.~\eqref{eq:stream_model_reprojection}, \eqref{eq:stream_point_consistency}, and \eqref{eq:stream_model_displacement}, leaving the underlying visual-inertial odometry system intact.
\item \textbf{w/o Feature-Free} removes the reprojection residual in Eq.~\eqref{eq:stream_model_reprojection}.
\item \textbf{w/o Depth Constraint} removes the residual in Eq.~\eqref{eq:stream_point_consistency}, the only factor that constrains per-frame depth scales using landmark observations. The scale model then reduces to a single shared scale for camera displacement and depth. We denote this variant by \textbf{w/o per-frame depth scales} in Table~\ref{tab:reconstruction_ablation}.
\item \textbf{w/o Pose Constraint} removes the relative displacement residual in Eq.~\eqref{eq:stream_model_displacement}.
\item \textbf{w/o shared alignment} removes the shared alignment described in Sec.~\ref{sec:stream_alignment}.
\item \textbf{w/ LingBot-Map} replaces HorizonStream with LingBot-Map under the same estimator settings.
\end{itemize}
\end{minipage}\par

\begin{table}[t]
\centering
\caption{Effects of model-derived factors, shared alignment, and backbone choice on VIStream pose tracking. Metrics and units follow Sec.~\ref{sec:datasets_protocols}.}
\label{tab:ablation}
\begingroup\footnotesize
\setlength{\tabcolsep}{2pt}
\begin{tabular*}{\columnwidth}{@{}l@{\extracolsep{\fill}}ccc@{}}
\toprule
Variant & \makecell{Oxford Spires\\ATE} & \makecell{KITTI-360\\rel. error} & \makecell{UMA-VI\\drift} \\
\midrule
VIStream (full) & 0.75/\textbf{0.6} & \textbf{1.23}/0.20 & \textbf{1.20}/3.6$^{29/30}$ \\
w/o model-derived factors & 1.57/0.8 & 2.96/0.23$^{7/8}$ & 1.61/5.4$^{29/30}$ \\
w/o Feature-Free & 1.37/0.7 & 2.06/0.20 & 1.66/5.1$^{29/30}$ \\
w/o Depth Constraint & 0.78/\textbf{0.6} & 2.35/0.20 & 1.40/4.4$^{29/30}$ \\
w/o Pose Constraint & 0.80/0.7 & 1.38/\textbf{0.19}$^{7/8}$ & 1.25/3.9$^{29/30}$ \\
w/o shared alignment & 2.12/4.1 & 7.22/0.87$^{2/8}$ & 2.66/17.5$^{28/30}$ \\
\midrule
w/ LingBot-Map & \textbf{0.69}/\textbf{0.6} & 1.70/0.21$^{7/8}$ & 1.23/\textbf{3.1}$^{29/30}$ \\
\bottomrule
\end{tabular*}
\endgroup
\par\vspace{2pt}\parbox{\columnwidth}{\scriptsize Means are computed over sequences without failure. A superscript $k/n$ marks their count. Bold: lowest translation or position error and, separately, lowest rotation or attitude error within each dataset, including ties.}
\end{table}

Removing all model-derived factors increases mean position ATE on Oxford Spires from 0.75\,m to 1.57\,m. Of the individual removals, omitting the Feature-Free factor produces the largest increase in mean Oxford position error and in mean UMA-VI translation drift. On KITTI-360, removing either the Feature-Free factor or the Depth Constraint factor increases relative translation error, although both variants still succeed on all eight drives. Removing the Pose Constraint factor reduces the number of successful drives from eight to seven.

\begin{figure}[t]
\centering
\includegraphics[width=\columnwidth]{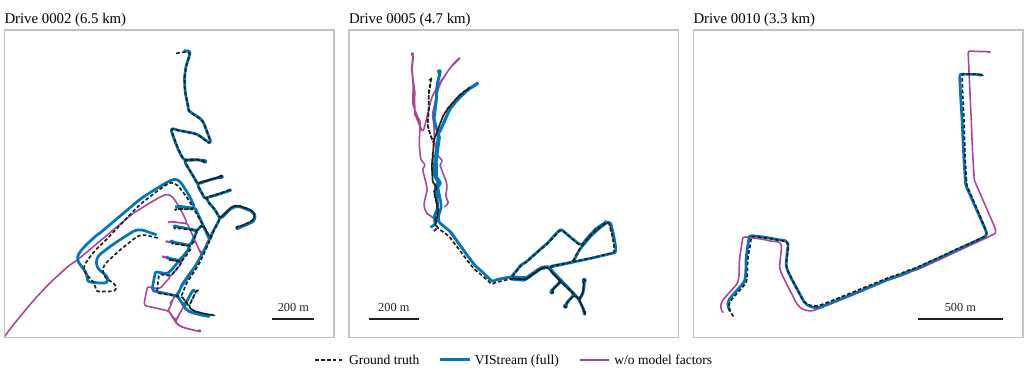}
\caption{Estimated and ground-truth trajectories on KITTI-360 drives 0002, 0005, and 0010. The estimates are from full VIStream and the variant without model-derived factors. For drive 0002, only the first 900\,s are shown.}
\label{fig:kitti360_ablation}
\end{figure}

Figure~\ref{fig:kitti360_ablation} shows that removing model-derived factors leads to substantial trajectory drift across all three KITTI-360 drives, while the full system remains close to the ground truth. During constant-velocity straight-line motion, motion estimation is underconstrained in monocular visual-inertial systems. By tightly fusing model predictions with visual and inertial measurements, VIStream effectively constrains pose estimation, helping limit speed and scale drift under weak inertial excitation. The shared alignment in Sec.~\ref{sec:stream_alignment} further enables the estimator to accommodate drift in model predictions. Removing the shared alignment reduces tracking success most sharply on KITTI-360, from eight successful drives to two.

To further validate VIStream's model-agnostic capability, we replace HorizonStream with LingBot-Map~\citep{Chen2026LingBotMap} using the same estimator settings. The two backbones yield comparable overall pose accuracy across the three datasets, showing that VIStream can integrate predictions from different streaming models.

To evaluate the contribution of per-frame depth-scale estimation to reconstruction, we compare the full system with the variant without per-frame depth scales on the Oxford Spires dataset in Table~\ref{tab:reconstruction_ablation}. Estimating depth scales from landmark constraints reduces the median depth-scale error from 5.6\% to 2.2\%, while the proportion of frames with errors above 10\% falls from 21.3\% to 3.9\%. The full system achieves lower reconstruction accuracy error, from 0.39\,m to 0.27\,m, and higher F1 at all three distance thresholds, with a small increase in completeness error from 0.75\,m to 0.77\,m.

\begin{table}[t]
\centering
\caption{Reconstruction ablation on the Oxford Spires dataset. We report the median depth-scale error and the percentage of frames with errors above 10\%.}
\label{tab:reconstruction_ablation}
\begingroup\footnotesize
\setlength{\tabcolsep}{2pt}
\begin{tabular*}{\columnwidth}{@{}l@{\extracolsep{\fill}}cc@{}}
\toprule
Metric & Full & w/o per-frame depth scales \\
\midrule
\multicolumn{3}{@{}l}{\textit{Reconstruction}} \\
Acc. [m] $\downarrow$ & \textbf{0.27} & 0.39 \\
Comp. [m] $\downarrow$ & 0.77 & \textbf{0.75} \\
F1 at 10\,cm $\uparrow$ & \textbf{0.45} & 0.41 \\
F1 at 20\,cm $\uparrow$ & \textbf{0.63} & 0.60 \\
F1 at 1\,m $\uparrow$ & \textbf{0.89} & 0.87 \\
\midrule
\multicolumn{3}{@{}l}{\textit{Depth-scale error}} \\
Median [\%] $\downarrow$ & \textbf{2.2} & 5.6 \\
Frames $>10\%$ [\%] $\downarrow$ & \textbf{3.9} & 21.3 \\
\bottomrule
\end{tabular*}
\endgroup
\end{table}

\begin{figure}[t]
    \centering
    \includegraphics[width=\columnwidth]{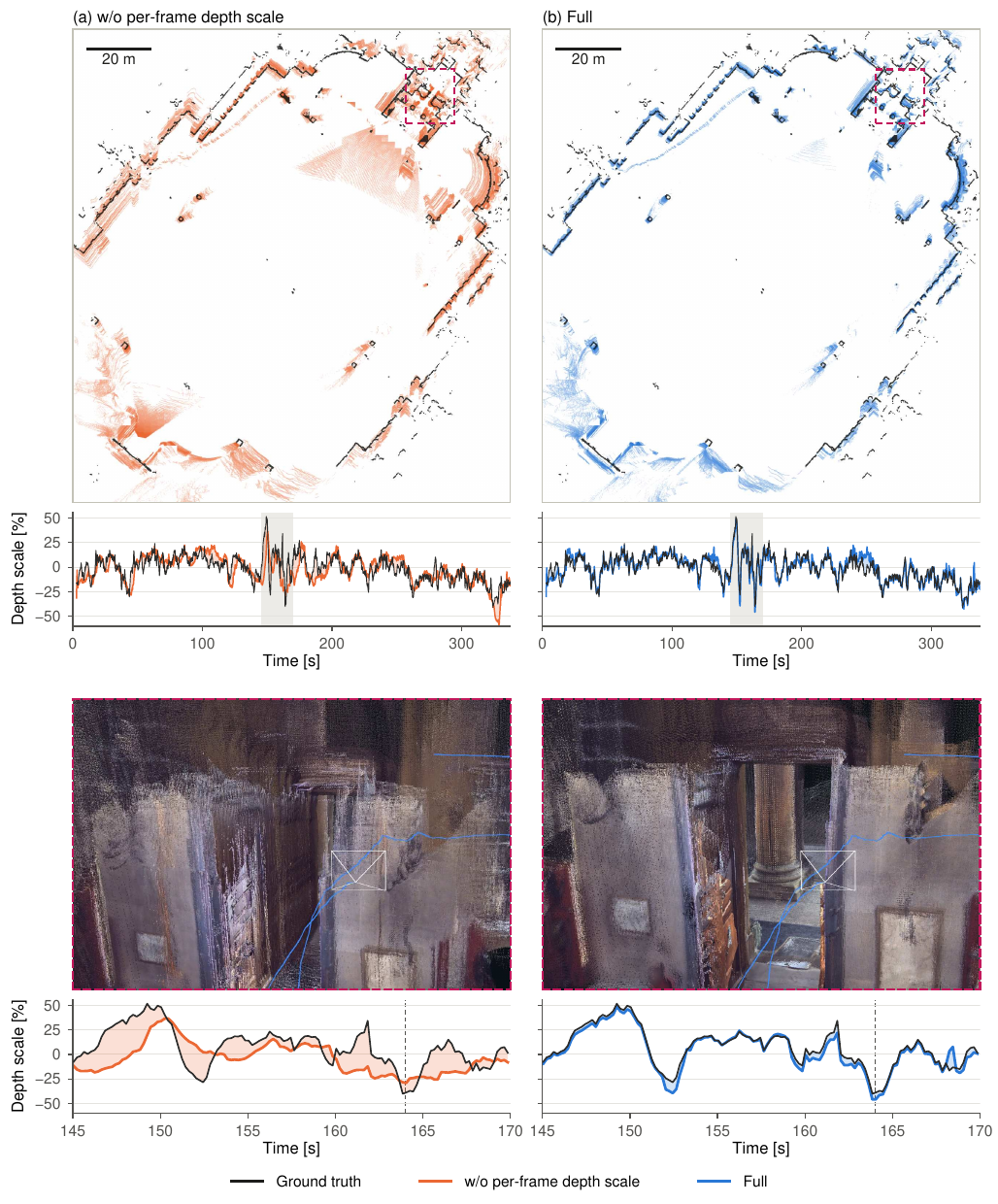}
    \caption{Reconstruction with and without per-frame depth scales on the Blenheim 05 sequence of Oxford Spires. Left: w/o per-frame depth scale. Right: Full. The top views compare reconstructed points with ground-truth walls. The curves show estimated and ground-truth depth scales over the full sequence and the highlighted interval. The local views show the reconstruction around the doorway and columns.}
    \label{fig:feature_anchored_reconstruction}
\end{figure}

Figure~\ref{fig:feature_anchored_reconstruction} illustrates how this scale correction affects reconstruction. Without per-frame depth scales, the applied scale misses rapid changes in the ground-truth depth scale, producing displaced walls and layered surfaces. The full system follows these changes more closely and brings neighboring depth predictions into better agreement, reducing the doubled structures around the doorway and columns.

\subsection{Runtime Analysis and Onboard Deployment}
\label{sec:streaming_runtime}
\label{sec:deployment}
We compare the asynchronous execution described in Sec.~\ref{sec:stream_parallelism} with synchronous execution on an Intel Xeon w7-2495X CPU and an NVIDIA RTX 6000 Ada GPU. Table~\ref{tab:runtime_breakdown} reports the mean processing time per call and the execution rate of each module.

Each module performs the same computation per call in both modes, so differences in the measured per-call times reflect runtime variability. As illustrated in Fig.~\ref{fig:runtime_timeline}, CPU tracking and optimization proceed alongside GPU inference. With VIStream configured for 10\,Hz pose updates, this overlap raises the measured optimization rate from 5.4 to 10.1\,Hz. The real-time factor drops from 2.13 to 0.89, indicating that VIStream can sustain real-time operation with asynchronous execution.

\begin{table}[t]
\centering
\caption{Module processing times and execution rates of VIStream under asynchronous and synchronous execution.}
\label{tab:runtime_breakdown}
\begingroup\footnotesize
\setlength{\tabcolsep}{1pt}
\begin{tabular*}{\columnwidth}{@{\extracolsep{\fill}}lcrr@{}}
\toprule
Metric / module & Processor & Asynchronous & Synchronous \\
\midrule
\textbf{Real-time factor} $\downarrow$ & --- & \textbf{0.89} & \textbf{2.13} \\
\midrule
\multicolumn{4}{@{}l}{\textbf{Time per call (ms)} $\downarrow$} \\
Feature tracking & CPU & 6.0 & 5.9 \\
Graph optimization & CPU & 64.6 & 74.8 \\
Model inference & GPU & 166.2 & 151.7 \\
\addlinespace
\multicolumn{4}{@{}l}{\textbf{Execution rate (Hz)} $\uparrow$} \\
Feature tracking & CPU & 20.1 & 10.7 \\
Graph optimization & CPU & 10.1 & 5.4 \\
Model inference & GPU & 3.9 & 2.7 \\
\bottomrule
\end{tabular*}\endgroup
\par\vspace{3pt}\parbox{\columnwidth}{\scriptsize Real-time factor is wall-clock processing time divided by data duration. A value of 1 corresponds to real-time processing. }
\end{table}

\begin{figure}[htbp]
\centering
\includegraphics[width=0.49\columnwidth]{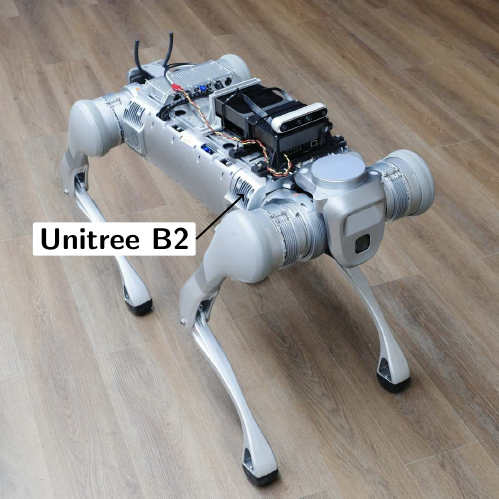}\hfill
\includegraphics[width=0.49\columnwidth]{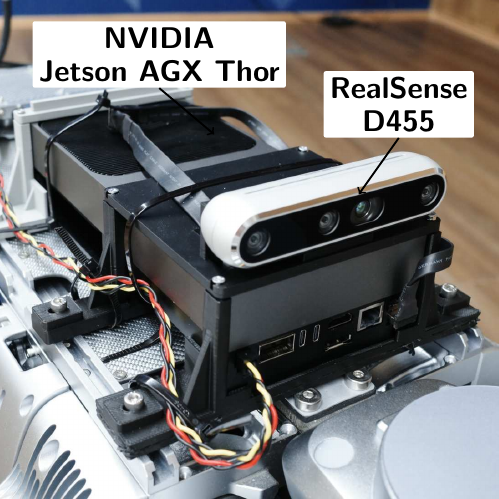}
\caption{Deployment of VIStream on our robot platform. The left panel shows the Unitree B2 quadruped, and the right panel shows the onboard NVIDIA Jetson AGX Thor and RealSense D455 camera.}
\label{fig:deployment_setup}
\end{figure}

We deploy VIStream on a Unitree B2 quadruped equipped with a RealSense D455 camera and an NVIDIA Jetson AGX Thor edge computing device (Fig.~\ref{fig:deployment_setup}). As the robot moves, VIStream processes the incoming images and IMU measurements on the Jetson to estimate the robot's pose and build a dense map in real time. We run the system in a long corridor, in a laboratory, and outdoors in both daylight and low light.

\begin{figure}[t]
\centering
\begin{minipage}[c]{0.91\columnwidth}
\begin{minipage}[t]{0.49\linewidth}
\centering
\parbox[c][0.70\linewidth][c]{\linewidth}{\centering\includegraphics[width=\linewidth,height=0.70\linewidth,keepaspectratio]{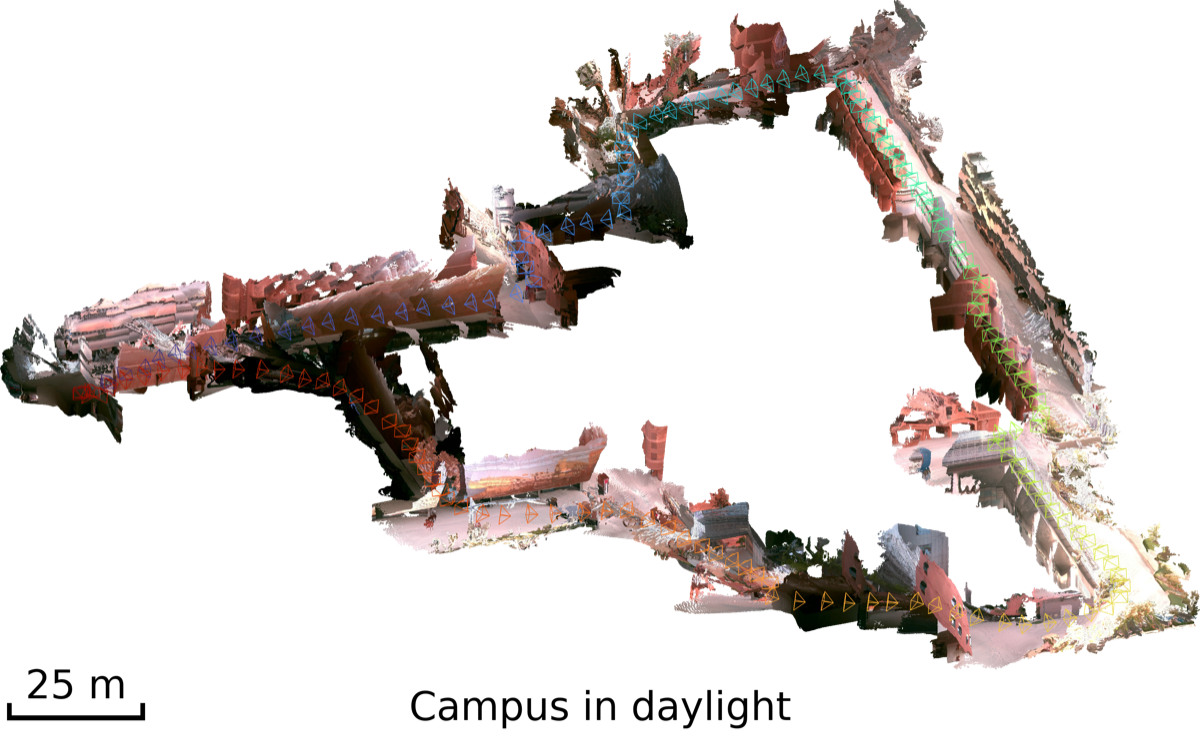}}
\par\smallskip{\small (a) Daylight}
\end{minipage}\hfill
\begin{minipage}[t]{0.49\linewidth}
\centering
\parbox[c][0.70\linewidth][c]{\linewidth}{\centering\includegraphics[width=\linewidth,height=0.70\linewidth,keepaspectratio]{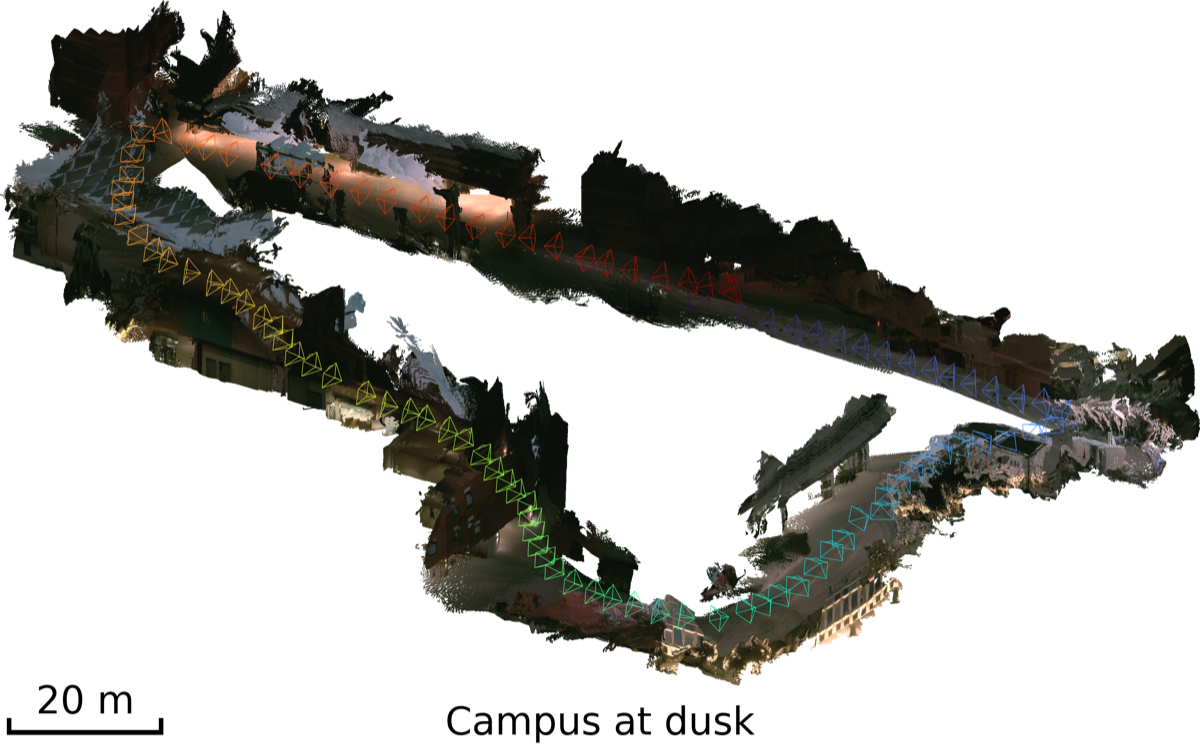}}
\par\smallskip{\small (b) Low Light}
\end{minipage}
\par\medskip
\begin{minipage}[t]{0.49\linewidth}
\centering
\parbox[c][0.70\linewidth][c]{\linewidth}{\centering\includegraphics[width=\linewidth,height=0.70\linewidth,keepaspectratio]{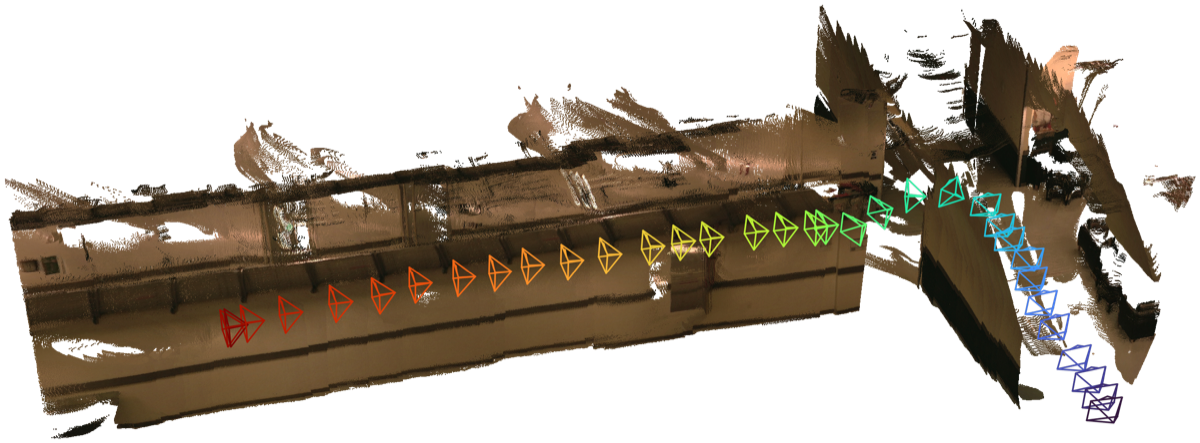}}
\par\smallskip{\small (c) Corridor}
\end{minipage}\hfill
\begin{minipage}[t]{0.49\linewidth}
\centering
\parbox[c][0.70\linewidth][c]{\linewidth}{\centering\includegraphics[width=\linewidth,height=0.70\linewidth,keepaspectratio]{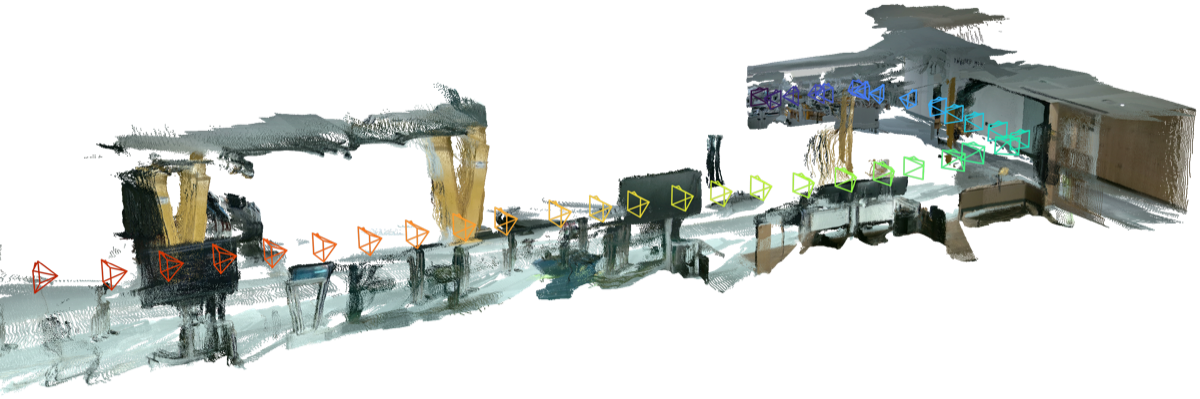}}
\par\smallskip{\small (d) Laboratory}
\end{minipage}
\end{minipage}\hfill
\begin{minipage}[c]{0.065\columnwidth}
\centering\includegraphics[width=\linewidth]{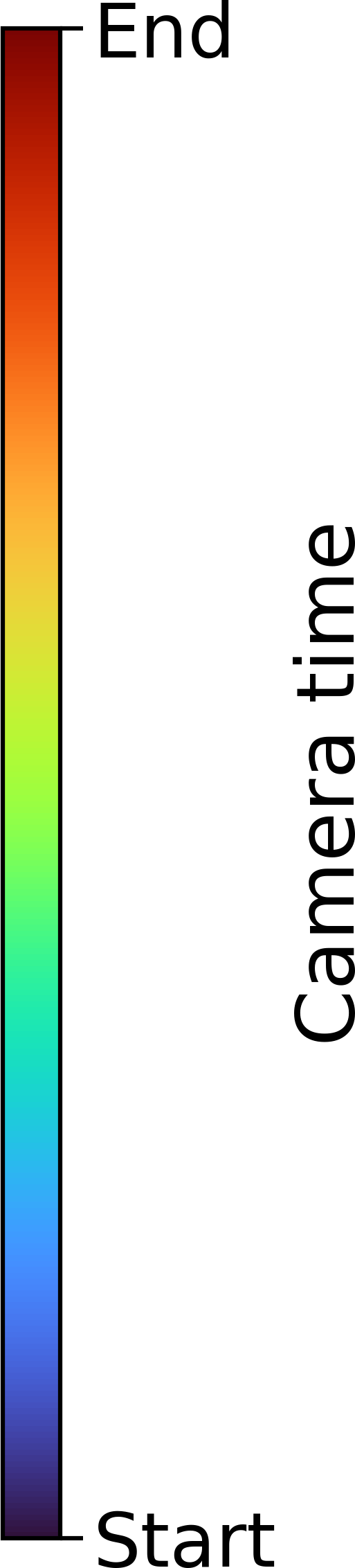}
\end{minipage}
\caption{Dense reconstructions produced by VIStream running onboard the Unitree B2. Panels (a) and (b) show outdoor routes in daylight and low light, respectively. Panels (c) and (d) show a long corridor and a laboratory. }
\label{fig:deployment_reconstructions}
\end{figure}

VIStream runs both visual-inertial estimation and streaming model inference locally on the Jetson AGX Thor. Its asynchronous architecture allows the estimator and the model to operate at different rates, supporting real-time estimation on the onboard platform. Table~\ref{tab:deployment_runtime} summarizes the processing time and execution rate of each component. Figure~\ref{fig:deployment_reconstructions} presents the reconstructions across the four environments. 

\begin{table}[t]
\centering
\caption{Runtime of VIStream on NVIDIA Jetson AGX Thor.}
\label{tab:deployment_runtime}
\begingroup\footnotesize
\setlength{\tabcolsep}{3pt}
\begin{tabular*}{\columnwidth}{@{\extracolsep{\fill}}lcc@{}}
\toprule
Module & \makecell{Time per call\\{[ms]}} & \makecell{Execution rate\\{[Hz]}} \\
\midrule
Feature tracking & 5.3 & 30.4 \\
Graph optimization & 47.5 & 9.9 \\
Model inference & 303 & 3.2 \\
\bottomrule
\end{tabular*}
\endgroup
\end{table}

\FloatBarrier
\section{Discussion and Conclusion}
We presented VIStream, a tightly coupled visual-inertial system for pose estimation and online metric-scale dense reconstruction from streaming 3D predictions. Feature-free initialization recovers metric scale and inertial states from predicted geometry and inertial measurements over short observation windows. During streaming estimation, model-derived factors jointly constrain visual-inertial states, tracked landmarks, and model adaptation parameters. Shared geometric alignment accommodates accumulated model drift, while per-frame depth scales use tracked landmarks as metric anchors to account for differences between predicted pose and depth scales. Hybrid keyframes and asynchronous CPU--GPU execution support real-time estimation alongside model inference.

Experiments demonstrate reliable initialization, accurate odometry over long trajectories, and robust tracking under degraded visual conditions. The ablations establish the contribution of model-derived factors to pose estimation and the importance of adapting the shared alignment. On Oxford Spires, VIStream achieves the highest mean reconstruction F1 scores among the evaluated methods. Estimating per-frame depth scales further reduces depth-scale and reconstruction accuracy errors and improves F1, with a small increase in completeness error. Together, these results show how model-predicted geometry strengthens visual-inertial estimation, while metric poses and landmark-anchored depth scales improve the consistency of dense reconstruction.

VIStream remains dependent on informative motion and reliable geometric predictions. Model adaptation assumes local geometric consistency in the predictions within each sliding window. Severe visual degradation can compromise both feature tracking and model predictions, as illustrated by the open-sky initialization failure. Future work will explore integrating inertial measurements as input into streaming 3D models to further exploit the potential of end-to-end learning for 3D reconstruction and state estimation.

\bibliographystyle{SageH}
\bibliography{references}

\end{document}